\documentclass[11pt]{article}
\usepackage[a4paper,margin=1in]{geometry}
\usepackage[T1]{fontenc}
\usepackage[utf8]{inputenc}
\usepackage{mathptmx}
\usepackage{amsmath,amssymb,amsthm}
\usepackage{setspace}
\usepackage{graphicx}
\graphicspath{{../}}
\usepackage{booktabs}
\usepackage{xcolor}
\usepackage{placeins}
\usepackage{float}
\usepackage{enumitem}
\usepackage[font=small,labelfont=bf,labelsep=colon]{caption}
\usepackage[authoryear,round]{natbib}
\usepackage{url}
\usepackage{hyperref}
\hypersetup{hidelinks,pdfauthor={Om Hari Yadav, Alejandro Rodriguez Dominguez},pdftitle={When Every Bank Falls at Once: Common Shocks, Training Seeds, and Graph Attention in Bank-Stock Panels},
 pdfkeywords={graph attention, common shocks, structured distribution shift, attention entropy, seed variance, underspecification, preregistration}}

\theoremstyle{plain}
\newtheorem{theorem}{Theorem}
\newtheorem{proposition}{Proposition}
\newtheorem{corollary}{Corollary}
\theoremstyle{definition}
\newtheorem{definition}{Definition}
\theoremstyle{remark}
\newtheorem{remark}{Remark}

\DeclareMathOperator{\JSD}{JSD}
\DeclareMathOperator{\Var}{Var}
\DeclareMathOperator{\Cov}{Cov}
\newcommand{\R}{\mathbb{R}}
\newcommand{\tablenotes}[1]{\par\smallskip\begin{minipage}{0.97\linewidth}\footnotesize\textit{Notes:} #1\end{minipage}}

\title{When Every Bank Falls at Once:\\Common Shocks, Training Seeds, and\\Graph Attention in Bank-Stock Panels}
\author{
Om Hari Yadav\\
\small Miralta Finance Bank, S.A.\\
\small Madrid, Spain\\
\small \texttt{oyadav@miraltabank.com}
\and
Alejandro Rodriguez Dominguez\\
\small Head of Quantitative Analysis and AI\\
\small Miralta Finance Bank, S.A.\\
\small Madrid, Spain\\
\small \texttt{arodriguez@miraltabank.com}
}
\date{}

\begin{document}
\maketitle

\begin{abstract}
Attention weights in graph neural networks are increasingly read as monitoring signals, yet the events a monitor exists to catch, such as a market-wide fall, often reach every node at once. This paper characterises how additive graph attention responds to such common shocks. We show that the response is governed by a single scalar determined by the trained attention weights and the direction of the shock. Under an exact common shift, its sign fixes whether attention concentrates or flattens, for a shift of any size and for every Schur-concave measure of concentration, while the magnitude of the response depends in addition on how attention mass is distributed across the regimes of the activation. Because training can reach either sign at comparable loss, independently trained models with similar forecasting error can read the same shock in opposite directions. We further show that divergence-based readouts depend on their reference distribution and need not follow concentration, derive a bound under which the results survive shocks that are only approximately common, and establish a contraction result for layer normalisation that offers an explanation for the weakening of the mechanism in the later blocks of deep networks. Preregistered tests on server metrics and bank-stock panels support the sign rule in shallow models and locate its limits in deep ones. The analysis yields a diagnostic that is computed from the weights before deployment, and it motivates validating attention-based monitors across shock directions, training seeds and network blocks rather than by average accuracy alone.
\end{abstract}

\noindent\textbf{Keywords:} Graph attention; common shocks; structured distribution shift; seed variance; underspecification\\
\noindent\textbf{JEL codes:} G01, G21, C45, C53

\clearpage

\section{Introduction}
\label{sec:intro}
On a day when markets fall, nearly every bank's share price falls with it. Models that learn which units to pay attention to have been proposed for monitoring such systems: graph neural networks in which each bank, sensor or server weighs its neighbours, and whose attention weights are read as explanations of what went wrong and, in this paper, as signals of how the system is changing~\citep{deng2021,zhao2020}. Yet the events these monitors exist to catch are often shared. A crash moves most banks; a power failure moves most sensors. Their use therefore raises a basic question for risk monitoring: what does an attention-based monitor see when a shock reaches every unit at once?

The question matters because the reading of such a monitor can depend on how the model was trained and not only on the data. In the application that motivated this study, a small graph attention model built to read stress in bank stocks, training runs that differed only in their random seed ranked the same crisis in opposite ways, although their forecasting errors were similar (Section~\ref{sec:bank}). A monitor whose verdict depends on its training seed cannot be validated by its average accuracy alone.

Existing work does not explain this behaviour. Results on the expressive power of graph attention describe which rankings of neighbours attention can represent~\citep{brody2022}, and Lipschitz analyses bound how much attention can change~\citep{dasoulas2021,castin2024}; neither determines the direction in which a trained model moves under a given shock. Studies of attention as explanation and of underspecification document that equally accurate models can disagree~\citep{jain2019,wiegreffe2019,damour2022}, but they do not identify what triggers the disagreement or which trained model will be affected.

This paper provides a theory of common-mode shifts in additive graph attention, the form used by GAT~\citep{velickovic2018} and by the anomaly detectors built on it. Its central result is that the response of a trained model to a shock shared by all nodes is governed by a single scalar, the projection of the shock direction on the sum of the two attention vectors. The sign of this scalar fixes whether attention concentrates or flattens, locally for any convex nondecreasing activation (Theorem~\ref{thm:entropy}), for shifts of any size (Corollary~\ref{cor:finite}) and for every Schur-concave measure of concentration (Theorem~\ref{thm:maj}). The theory then separates three properties that are usually treated together: the direction of the response, which depends on the sign alone; its magnitude, which also depends on the distribution of attention mass across activation regimes; and the behaviour of divergence-based readouts, which depends in addition on the reference distribution (Propositions~\ref{prop:ref} and~\ref{prop:jsd}). Finally, it delimits the mechanism through a robustness bound for shocks that are only approximately common (Proposition~\ref{prop:hetero}) and a contraction result for layer normalisation (Proposition~\ref{prop:ln}). Because the scalar is computed from the weights alone, the theory yields a diagnostic that identifies, before any event is observed, how a given trained model will read a common shock.

We assess the theory in preregistered tests whose predictions and pass criteria were written down before the corresponding models were trained. Shared and local shifts of identical timing and per-metric size are injected into two public server datasets~\citep{su2019,abdulaal2021}, and market-wide falls and rallies in panels of listed bank stocks supply real common shocks. The sign rule is supported in shallow models and weakens with depth, where its failures are traced to layer normalisation in the later blocks. Throughout, the attention-divergence readout serves as a measurement device and not as a description of a deployed system, and market-wide moves in bank equity are treated as a setting for model validation and not as a measure of banking distress.

The remainder of the paper is organised as follows. Section~\ref{sec:lit} reviews the related literature. Section~\ref{sec:theory} develops the theory. Section~\ref{sec:data} describes the data and empirical design, and Section~\ref{sec:results} presents the results and evaluates the theoretical predictions. Section~\ref{sec:discussion} discusses the implications for risk monitoring, and Section~\ref{sec:disc} concludes. Appendix~\ref{app:prereg} lists all preregistered predictions and checks the theory against the data, Appendix~\ref{app:proofs} contains the proofs, and Appendix~\ref{sec:numerics} reports numerical checks of the theoretical results.

\section{Related Literature}
\label{sec:lit}
This paper relates to research on the expressive power of graph attention, the reliability of attention as an explanation, underspecification and the reporting of variation across training runs, and anomaly detection with graph neural networks.

A first literature studies what graph attention can express. \citet{brody2022} showed that GAT's attention is static, in that the ranking of a node's neighbours does not depend on the node itself, and proposed GATv2 to remove the restriction; graph attention can also become uninformative or oversmooth in deep or noisy regimes~\citep{fountoulakis2023,wu2023oversmoothing}. Dot-product attention~\citep{vaswani2017} scores a pair of nodes through a bilinear form rather than through an activation applied to a sum. Our cancellation result follows from the same decomposition, applied not to expressivity but to a shift in the data. Unlike static ranking, concentration can change without any rank reversal. Global and local Lipschitz analyses of attention~\citep{dasoulas2021,castin2024} bound response magnitude rather than its orientation. Attention non-identifiability~\citep{brunner2020} concerns alternative weights yielding the same output, whereas our empirical comparisons concern separately trained models with similar aggregate forecasting error. The projection and rescaling geometry of layer normalization is established~\citep{brody2023ln}; we use it to derive a conditional common-shift limit. Our focus, however, is not what attention can represent in principle. We study how a trained model's attention responds to a shock shared by every node and how that response can be predicted from its weights.

A related literature asks whether attention can be trusted as an explanation. \citet{jain2019} showed that attention weights need not explain predictions; \citet{wiegreffe2019} answered that the variation of attention across training seeds is the right benchmark for judging explanations; and attention has since been found unstable across seeds~\citep{hu2023seat}. For graphs, attention-based interpretations are unstable under perturbations of training and test data~\citep{hu2025}, self-interpretable models trained from different seeds disagree because of redundancy~\citep{tai2025}, and GATv2 is sensitive to initialisation on small sparse graphs~\citep{neumeier2023}. These studies establish that attention can be unstable, but they largely leave open what triggers the instability, through what mechanism, and how to tell in advance which trained model will be affected. The distinction is consequential: instability that can be predicted from the weights can be checked before deployment, whereas instability that cannot be predicted can only be averaged over.

Our work also relates to underspecification. Models that fit their training data equally well can behave differently once the data shift~\citep{damour2022}, and reports of averages over training runs can hide variation large enough to change conclusions~\citep{reimers2017,bouthillier2021}. Solutions reached from different seeds can be compared through the loss barriers along linear paths between them~\citep{entezari2022}. We document a specific instance: two mirror-image groups of solutions that fit the data about equally well and read the same shock in opposite directions.

Applications of graph attention to monitoring include graph anomaly detectors for multivariate sensor and server data, which score pairs of sensors additively and use attention to explain anomalies~\citep{deng2021}, and forecasters that combine feature-oriented and time-oriented attention~\citep{zhao2020}. They are evaluated on public benchmarks such as the Server Machine Dataset~\citep{su2019} and the Pooled Server Metrics dataset~\citep{abdulaal2021}, although standard time-series anomaly benchmarks have known weaknesses~\citep{wukeogh2023,kim2022}. We therefore rely on controlled injections to study the mechanism and on market-wide moves in bank stocks for real common-mode events.

Relative to this work, the paper differs in three respects. The first is the object of study: results on expressivity and Lipschitz continuity describe what attention can represent and how much it can move, whereas we characterise the direction in which a trained model moves under a specified shock. The second is predictability: the literature on the stability of explanations and on underspecification documents that equally accurate models can disagree, whereas we give a scalar, computed from the weights before any test data are scored, that identifies which run will respond in which way. The third is the nature of the evidence: the predictions were written down before the corresponding models were trained, and they are tested on real market-wide events as well as on controlled injections. These questions matter to supervisors of banking systems and operators of large server fleets, whose monitors are exposed to precisely the shocks that every unit shares.

\section{A Theory of Common-Mode Shifts in Graph Attention}
\label{sec:theory}

\subsection{Setting}
\label{sec:setting}
Node $j$ has an embedding $h_j=Wz_j$. For a receiver $i$, attention is $\alpha_{ij}=\exp e_{ij}/\sum_{k\in\mathcal N(i)}\exp e_{ik}$. Additive scoring uses $e_{ij}=\phi(y_{ij})$ with $y_{ij}=a_1^\top h_i+a_2^\top h_j$; GAT takes $\phi(y)=\max(y,\lambda y)$ with $\lambda=0.2$. GATv2 uses $e_{ij}=a^\top\phi(W_1h_i+W_2h_j)$ and dot-product attention $e_{ij}=(Qh_i)^\top(Kh_j)/\sqrt d$~\citep{vaswani2017}.

\begin{definition}[Common-mode shift]
A \emph{common-mode shift} of size $s$ in direction $u_0$ adds $s\,u_0$ to every embedding.
\end{definition}

Two readouts are computed from one trained forecaster: the \emph{attention-divergence readout}
\[
d(t)=\frac1N\sum_i\JSD(\alpha_{i\cdot,t}\|\bar\alpha_{i\cdot})
\]
against the training-period mean attention, and the \emph{mean attention entropy} $H(t)$. Prediction error and model-free statistics are reported for reference. Under a common-mode shift every $y_{ij}$ moves by the same amount $s\Delta_0$, with
\[
\Delta_0=(a_1+a_2)^\top u_0 .
\]
The value of $\Delta_0$ depends on the trained attention vectors and on the direction $u_0$, which must be specified; in the prospective experiments it is estimated from training data (Section~\ref{sec:models}).

\subsection{Exact cancellation and the entropy sign}
\label{sec:cancel}
\begin{proposition}[Exact cancellation]\label{prop:cancel}
If, for every $j\in\mathcal N(i)$, $y_{ij}$ and $y_{ij}+s\Delta_0$ lie on the same side of every kink of $\phi$ and $\phi$ is affine there with a common slope, then $\alpha_{i\cdot}$ is unchanged.
\end{proposition}

The proposition says that additive attention cannot see a shift shared by every node as long as every logit moves by the same constant, which the softmax removes. More generally, attention is unchanged if and only if $\phi(y_{ij}+s\Delta_0)-\phi(y_{ij})$ is the same for every neighbour $j$; a common affine slope is a sufficient condition.

The absence of a kink crossing is not sufficient. For LeakyReLU, a receiver with one score below the kink and one above changes its attention under any shift that leaves both where they are, because the two logits move at slopes $\lambda$ and~1.

\begin{theorem}[Entropy sign]\label{thm:entropy}
Let $\phi$ be nondecreasing and convex, differentiable at every $y_{ij}$, $j\in\mathcal N(i)$, and let $H(s)$ be the entropy of $\alpha_{i\cdot}$ under the shift. Then
\begin{align*}
\frac{dH}{ds}\Big|_{s=0}&=-\Delta_0\,\Cov_{\alpha}\!\big(\phi'(y),\,\phi(y)\big),\\
\Cov_{\alpha}\!\big(\phi'(y),\phi(y)\big)&\ge0,
\end{align*}
with the covariance taken over $j\sim\alpha_{i\cdot}$. If $\phi$ is strictly increasing, the covariance is zero only if $\phi'$ is constant on the support of $\alpha_{i\cdot}$. Hence, whenever the entropy derivative is nonzero, $\operatorname{sign}(dH/ds)=-\operatorname{sign}(\Delta_0)$: negative $\Delta_0$ flattens attention and positive $\Delta_0$ sharpens it.
\end{theorem}

The theorem says that, whenever entropy changes at first order, the direction of the response is fixed by the sign of one number and not by the data on the day of the shock. It concerns the response of one receiver's attention to a shift of a fixed input, not a comparison between event days and quiet days, so whether the sign also predicts the direction of an AUROC is an empirical question.

Because $\Delta_0$ depends only on the trained attention vectors and on the direction of the shift in embedding space, two models trained identically except for the seed can have opposite signs and therefore respond to the same shock in opposite directions.

The theorem covers LeakyReLU away from its kink, ELU and softplus. Its convexity condition is needed, as the numerical checks of Appendix~\ref{sec:numerics} show for GELU. The theorem is local, but the same argument applies at every point of an exact common-mode shift.

\begin{corollary}[Entropy sign for shifts of any size]\label{cor:finite}
Let $\phi$ be continuous, nondecreasing and convex, and differentiable except at finitely many points. Along an exact common-mode shift of size $s\ge0$, $H(s)$ is nonincreasing if $\Delta_0>0$, nondecreasing if $\Delta_0<0$, and constant if $\Delta_0=0$.
\end{corollary}

The corollary removes the first-order restriction for exact common-mode shifts: the sign of $\Delta_0$ fixes the direction of the entropy change for a shift of any size, including receivers whose scores straddle the kink. It does not say that entropy changes, since the covariance can vanish, for example while all of a receiver's scores stay on one linear piece.

\subsection{Regimes of LeakyReLU attention}
\label{sec:regimes}
\begin{corollary}[Regimes of LeakyReLU attention]\label{cor:regime}
Let $0<\lambda<1$ and $s\ge0$. For a receiver with all $y_{ij}>0$: if $\Delta_0\ge0$ attention is unchanged at every $s$; if $\Delta_0<0$ it is unchanged for $s<\min_jy_{ij}/|\Delta_0|$ and, for $s>\max_jy_{ij}/|\Delta_0|$, every log-ratio $\log(\alpha_{ij}/\alpha_{ik})$ is multiplied by $\lambda$ (flattening). For all $y_{ij}<0$ the roles reverse, and log-ratios are eventually multiplied by $\lambda^{-1}$ (sharpening).
\end{corollary}

The corollary describes the finite-size behaviour of LeakyReLU for receivers whose scores start in one regime, and agrees in direction with Theorem~\ref{thm:entropy} and Corollary~\ref{cor:finite}. For LeakyReLU, $\phi'$ takes only the values $\lambda$ and $1$, so the covariance in Theorem~\ref{thm:entropy} is zero for any receiver whose neighbourhood lies within one regime, and positive only when the neighbourhood straddles the kink.

In trained GATs most receivers cross the kink during a large common-mode shift (Section~\ref{sec:discovery}), so the finite-shift results, Corollaries~\ref{cor:finite} and~\ref{cor:regime}, are the operative mechanism there. For smooth activations such as ELU and softplus, the theorem itself is the operative mechanism.

\subsection{Dot-product, GATv2, and multi-head attention}
\label{sec:dot}
\begin{proposition}[Dot-product attention]\label{prop:dot}
With $x_j=v^\top h_j$ and $v=K^\top Qu_0/\sqrt d$, the shifted attention is $\alpha^{(s)}_{ij}\propto\alpha_{ij}e^{sx_j}$ exactly. $D(s)=\mathrm{KL}(\alpha_{i\cdot}\|\alpha^{(s)}_{i\cdot})$ is convex and nondecreasing on $s\ge0$ with $D(s)=\frac{s^2}{2}\Var_\alpha(x)+O(s^3)$, positive for $s>0$ unless $x$ is constant on $\mathcal N(i)$, and $dH/ds|_0=-\Cov_\alpha(x,\log\alpha)$ has no sign fixed by the architecture.
\end{proposition}

The proposition says that a single dot-product layer moves steadily away from its unshifted attention as the shift grows, unless the projected shift $x_j$ is constant across neighbours, in which case attention is unchanged, and that the direction of its entropy change is not fixed by the architecture.

The proposition concerns the KL divergence from the unshifted attention, whereas the empirical readout is the Jensen--Shannon divergence from a time-averaged reference. How that readout behaves under a dot-product layer is therefore an empirical question, which Section~\ref{sec:discovery} examines. Nor does the proposition imply an ordering of seed dispersion across architectures; the ordering tested in Section~\ref{sec:results} is a hypothesis motivated by it.

\begin{remark}[GATv2 and multi-head attention]\label{rem:gatv2}
For GATv2 the first-order tilt is $t_j=\sum_k a_kd_k\phi'(z_{ijk})$ with $d=(W_1+W_2)u_0$: each hidden unit carries its own signed weight $a_kd_k$, so units of opposite sign partly offset each other, and no single sign governs the response. With several heads, each head has its own $\Delta_0^{(h)}$, and a readout averaged over heads mixes responses of both signs.
\end{remark}

\subsection{Entropy of the time-averaged reference}
\label{sec:reference}
\begin{proposition}[Entropy of the time-averaged reference]\label{prop:ref}
Let $\bar\alpha_{i\cdot}=\frac1T\sum_t\alpha_{i\cdot,t}$ be a receiver's mean attention over a reference period. Then $H(\bar\alpha_{i\cdot})\ge\frac1T\sum_tH(\alpha_{i\cdot,t})$, with equality only if $\alpha_{i\cdot,t}$ is constant over the period.
\end{proposition}

The proposition shows that the reference has at least the average entropy of the days it averages. It says nothing about the median day or an event day, and nothing about distances in Jensen--Shannon divergence.

In particular, it does not show that attention which flattens moves closer to the reference, and entropy alone cannot decide that: attention that is already flatter than its reference moves further from it when it flattens, so entropy and the divergence readout can rise together. The following proposition gives sufficient conditions under which flattening does lower the readout.

\begin{proposition}[When flattening lowers the divergence readout]\label{prop:jsd}
Fix a receiver $i$, write $q=\bar\alpha_{i\cdot}$ for its reference and $J(p)=\JSD(p\|q)$. Then $J$ is convex on the probability simplex, and for $\lambda\in[0,1]$:
\begin{enumerate}[label=(\alph*),leftmargin=2em,itemsep=0pt]
\item if the shifted attention is $\alpha'=(1-\lambda)\alpha+\lambda q$, then $J(\alpha')\le(1-\lambda)J(\alpha)$;
\item if $\alpha'=(1-\lambda)\alpha+\lambda u$ with $u$ uniform on $\mathcal N(i)$, then $J(\alpha')\le(1-\lambda)J(\alpha)+\lambda J(u)$, so for $\lambda>0$ the readout falls whenever $J(u)<J(\alpha)$, that is, whenever uniform attention is closer to the reference, in Jensen--Shannon divergence, than the current attention is;
\item no condition on entropy alone suffices: there are $q$, $\alpha$ and $\alpha'$ with $H(\alpha')>H(\alpha)$ and $J(\alpha')>J(\alpha)$;
\item along an exact common-mode shift of additive attention, wherever $\phi$ is differentiable at every $y_{ij}+s\Delta_0$,
\[
\frac{dJ}{ds}=\frac{\Delta_0}{2}\,\Cov_{\alpha(s)}\Big(\phi'(y+s\Delta_0),\,\log\frac{2\alpha(s)}{\alpha(s)+q}\Big).
\]
\end{enumerate}
\end{proposition}

With two neighbours, every flattening that preserves the ranking of the neighbours is a mixture with the uniform distribution, so part (b) applies exactly. Its condition compares the distance of uniform attention from the reference with that of the current attention. It is not the condition that the reference is closer to uniform than the current attention, which can hold while part (b) fails.

With more neighbours, the flattening produced by LeakyReLU, which multiplies log-ratios by $\lambda$ (Corollary~\ref{cor:regime}), is a power transformation $\alpha_j^\lambda/\sum_k\alpha_k^\lambda$ rather than a mixture, so parts (a) and (b) give sufficient conditions and not a characterisation.

Part (d) gives the exact instantaneous rate along the path the shift actually follows. When attention flattens ($\Delta_0<0$), the readout is falling at a given shift size if and only if the neighbours with the larger activation derivative $\phi'$ are those that current attention weights more heavily than the reference, in the sense of a positive covariance between $\phi'$ and $\log(2\alpha/(\alpha+q))$. Because the covariance, written $C(s)$, can change sign during a finite shift, the total change
\[
J(S)-J(0)=\frac{\Delta_0}{2}\int_0^S C(s)\,ds
\]
depends on the whole path and not on its sign at any one point. Part (d) also shows why entropy alone does not decide the direction: the sign depends on where current attention sits relative to the reference, which entropy does not record.

Proposition~\ref{prop:ref} says that the reference has high entropy on average, which does not imply the condition of part (b) on any particular day. Whether flattening lowers the readout in trained models is therefore an empirical question (Section~\ref{sec:robust}). GDN, whose reference attention is dominated by static sensor embeddings (Section~\ref{sec:gdn}), is a case in which the condition need not hold.

\subsection{Concentration ordering and heterogeneous shifts}
\label{sec:extensions}
The sign rule does not depend on the choice of entropy as the measure of concentration.

\begin{theorem}[Majorization under common shifts]\label{thm:maj}
Fix a neighbourhood and let $p_j(c)\propto\exp\{\phi(y_j+c)\}$, where $\phi$ is convex and nondecreasing. If $c_2\ge c_1$, then $p(c_2)$ majorizes $p(c_1)$.
\end{theorem}
\begin{proof}
Order the $y_j$ decreasingly. Both probability vectors have this ordering. By convexity, the increment $\phi(y_j+c_2)-\phi(y_j+c_1)$ is nonincreasing in the index $j$. Consequently the ratios $p_j(c_2)/p_j(c_1)$ are nonincreasing. Their weighted mean under $p(c_1)$ is one. The differences $p_j(c_2)-p_j(c_1)$ therefore change sign at most once, from nonnegative to nonpositive, and sum to zero. Every initial partial sum is nonnegative, which is the defining majorization inequality.
\end{proof}

The result applies to $c=s\Delta_0$. It extends the entropy ordering in Corollary~\ref{cor:finite} to every Schur-concave uncertainty functional, including R\'enyi entropy of positive order. The sum of squared attention weights and the largest attention weight are nondecreasing in $c$. No strict change is implied when the activation increments are constant across neighbours.

The magnitude of the response depends on a second quantity. For any differentiable logit path $e(s)$, write $t_j=e'_j(s)$ and $p=\operatorname{softmax}(e(s))$. Then $p'_j=p_j(t_j-\mathbb E_p t)$, so the local total variation sensitivity is
\[
\tfrac12\,\mathbb E_p\big|t-\mathbb E_p t\big| ,
\]
which vanishes exactly when $t$ is constant. In additive attention under an exact common shift it equals $\tfrac12|\Delta_0|\,\mathbb E_p|\phi'-\mathbb E_p\phi'|$. For LeakyReLU, if $w$ is the attention mass on positive pre-activations, this reduces, away from kinks, to
\[
|\Delta_0|\,(1-\lambda)\,w(1-w).
\]

The same trained scalar therefore governs orientation, while sensitivity also depends on the distribution of mass across activation regimes. A small sensitivity indicates that attention barely moves and does not by itself make a readout informative. For dot-product attention the corresponding tilt is $x_j$ from Proposition~\ref{prop:dot}; for GATv2 it is the tilt in Remark~\ref{rem:gatv2}. These identities follow from the softmax Jacobian and are used as diagnostics.

The next result covers shifts that are only approximately common.

\begin{proposition}[Robustness to heterogeneous shifts]\label{prop:hetero}
Suppose $h_j(s)=h_j+su_0+\varepsilon_j(s)$ and $\phi$ is $L$-Lipschitz on the relevant pre-activation intervals. Let $p(s)$ denote ideal attention and $\widetilde p(s)$ the perturbed attention on a fixed neighbourhood of size $m\ge2$. Define
\[
\delta=L\max_j|a_1^\top\varepsilon_i(s)+a_2^\top\varepsilon_j(s)|.
\]
Then $\operatorname{TV}(p,\widetilde p)\le\tanh(\delta)$ and
\[
|H(\widetilde p)-H(p)|\le b\log(m-1)+h_2(b),
\quad b=\min\{\tanh(\delta),1-1/m\},
\]
where $h_2(b)=-b\log b-(1-b)\log(1-b)$ with continuous endpoint conventions.
\end{proposition}
\begin{proof}
The logit errors lie in $[-\delta,\delta]$, so the probability ratios lie in $[e^{-2\delta},e^{2\delta}]$. For any ratio $r$ in this interval, $|r-1|\le\tanh(\delta)(r+1)$. Summing against $p$ gives the total variation bound. A maximal coupling of the two categorical variables has disagreement probability $t=\operatorname{TV}(p,\widetilde p)$. Conditioning on disagreement gives both conditional entropies at most $h_2(t)+t\log(m-1)$, which bounds the entropy difference. Maximizing this expression over $0\le t\le\tanh(\delta)$ gives the stated bound.
\end{proof}

If the initial input is unperturbed, an ideal entropy change larger in absolute value than this bound retains its sign. If both endpoints are perturbed, the two bounds must be added. The guarantee concerns the endpoints of the shift and does not assert monotonicity along a heterogeneous path.

For a factor shock with node-specific loadings $B_j$, one may set $u_0=\bar B u$ and $\varepsilon_j(s)=s(B_j-\bar B)u$. The guarantee then depends on exposure dispersion as well as shock magnitude.

\subsection{Normalization and contraction of node differences}
\label{sec:lnorm}
\begin{proposition}[Common-shift contraction under layer normalisation]\label{prop:ln}
Let $x_j(s)=su+v_j$ in $\R^d$, with fixed $v_j$, and let $P=I-\mathbf1\mathbf1^\top/d$. For $Pu\ne0$, fixed $\epsilon>0$ and shared affine parameters $\gamma,\beta$, define
\[
N(x)=\gamma\odot\frac{Px}{\sqrt{\|Px\|^2/d+\epsilon}}+\beta.
\]
As $s\to+\infty$, all $N(x_j(s))$ converge to $\gamma\odot\sqrt d Pu/\|Pu\|+\beta$, and their pairwise differences are $O(s^{-1})$. For fixed linear query and key maps, dot-product attention computed from these normalized embeddings converges to uniform attention on each fixed neighbourhood.
\end{proposition}
\begin{proof}
Divide numerator and denominator by $s$. The resulting function of $1/s$ is continuously differentiable near zero because $Pu\ne0$. Its value at zero is independent of $j$, and its deviation from that value is $O(s^{-1})$. The query vectors remain bounded and the differences of key vectors are $O(s^{-1})$. Hence within-receiver logit differences vanish at that rate. Continuity of softmax gives the uniform limit.
\end{proof}

The proposition concerns the inputs to a single normalization operation. If $Pu=0$, normalization instead removes the common displacement exactly and need not homogenize the nodes. Residual paths, nonlinear transformations, changing neighbourhoods and edge-dependent score biases may prevent the uniform limit.

The result supplies a candidate mechanism for the later-block observations in Section~\ref{sec:mech}.

\subsection{Testable implications}
\label{sec:implications}
Table~\ref{tab:map} lists the empirical content of the theory and where it is examined. The theoretical results were also verified numerically on random instances (Appendix~\ref{sec:numerics}).

\begin{table}[t!]
\centering\small
\caption{Testable implications of the theory and where they are examined.}
\label{tab:map}
\begin{tabular}{@{}llp{6.6cm}p{4.4cm}@{}}
\toprule
& Result & Implication & Tested in\\
\midrule
H1 & Prop.~\ref{prop:cancel} & A shared shift leaves attention unchanged when all logits move by a common constant & Section~\ref{sec:discovery} (receiver level)\\
H2 & Thm.~\ref{thm:entropy}, Cors.~\ref{cor:finite}, \ref{cor:regime} & The sign of $\Delta_0$ fixes the direction of the entropy response (proved); that it predicts the direction of AUROC is an empirical hypothesis & Tables~\ref{tab:prereg}, \ref{tab:real}, \ref{tab:scalereal} (P1, R1, T1--T3)\\
H3 & Prop.~\ref{prop:dot} & A single dot-product layer has no sign-fixed response; motivated hypothesis: seed dispersion GAT $>$ GATv2 $>$ dot-product & Tables~\ref{tab:prereg}, \ref{tab:real}, \ref{tab:scalereal} (P3, R4, S6)\\
H4 & Remark~\ref{rem:gatv2} & Heads of opposite sign dilute the effect; empirical prediction: head-averaged AUROC rises with the share of heads with $\Delta_0\ge0$ & Table~\ref{tab:scalereal} (S2, S3, L3)\\
H5 & Props.~\ref{prop:ref}, \ref{prop:jsd} & Along a mixture path toward uniform attention, flattening lowers the readout when uniform attention is closer to the reference than current attention (sufficient condition); Prop.~\ref{prop:jsd}(d) gives the local rate along the actual shift & Table~\ref{tab:scalereal} (J1, J2), Section~\ref{sec:mech} (GDN)\\
H6 & Props.~\ref{prop:cancel}--\ref{prop:dot} & Shared shifts show more seed instability than local ones (a tested hypothesis, not implied); heterogeneous anomalies need not show it & Tables~\ref{tab:prereg}, \ref{tab:real} (P4, R5, P5)\\
H7 & Props.~\ref{prop:cancel}--\ref{prop:dot}, \ref{prop:ln} & Later blocks of deep models no longer receive a common-mode shift & Table~\ref{tab:scalereal} (L1, L2, L5), Section~\ref{sec:mech} (N1--N3)\\
\bottomrule
\end{tabular}
\end{table}

\section{Data and Design}
\label{sec:data}

\subsection{Server Metrics and Injected Shifts}
\label{sec:server}
The Server Machine Dataset~\citep{su2019} (SMD) records 38 metrics per machine; we use six machines for discovery and six others, never used before, for confirmation. The Pooled Server Metrics dataset~\citep{abdulaal2021} (PSM) records 25 metrics from a different operator. Each series is standardised on its first 6{,}000 steps, which serve for training, and the following 12{,}000 serve for testing. Into the test period we inject 40 events of 30 steps. A \emph{shared} event adds 3 standard deviations to every metric and a \emph{local} event adds it to three random metrics; timing and per-metric size are identical, so the two conditions differ in whether the shift is common-mode and, necessarily, in how many metrics move: on SMD the shared shift is $\sqrt{38/3}\approx3.6$ times larger in Euclidean norm. The comparison therefore holds the per-metric shift fixed, not the total perturbation. Both datasets also contain labelled real anomalies, which we analyse separately. Because standard time-series anomaly benchmarks have known weaknesses~\citep{wukeogh2023,kim2022}, we rely on controlled injections to study the mechanism.

\subsection{Bank-Stock Panels and Market-Wide Events}
\label{sec:panels}
Markets supply real common-mode events: on some days nearly every bank's stock falls or rises together. We use 23 panels of daily returns of the largest listed banks in a region around a period of stress, from North America, Europe and Asia over three decades, with prices retrieved from public sources. A \emph{market-wide fall} is a day on which the cross-bank mean standardised return is at most $-1$ and at least 80\% of banks fall; a \emph{rally} is the mirror image; a \emph{local} event is a day on which at most 20\% of banks move by more than 2.5 standard deviations, at least one by more than 3, and the mean move is below 0.5; quiet days are the negatives. Events are defined from returns alone, without crisis labels, and returns are standardised with the mean and standard deviation of each panel's first half.

\subsection{Descriptive Statistics}
\label{sec:desc}
The panels cover 1995 to 2026 and contain 9 to 40 banks (median 24) and 378 to 801 trading days, 13{,}960 in all (Table~\ref{tab:desc}). The panels are not independent: several U.S.\ panels overlap in time and share banks. Bank stocks move together: in the median panel the average pairwise correlation of daily returns is 0.47 (range 0.06 to 0.74), and the median absolute daily return is 1.46\%. The test halves contain 490 market-wide falls, 498 rallies, 417 local events and 3{,}387 quiet days. Events are unevenly spread: the panel around the global financial crisis contains 95 falls in its test half, while the panel of U.S.\ regional banks in 2009 contains none, so a panel enters the analysis of an event type only if its test half contains at least five such events.

\begin{table}[t!]
\centering\small
\caption{Bank-stock panels. Event counts refer to the test half of each panel.}
\label{tab:desc}
\begin{tabular}{@{}lcccccc@{}}
\toprule
Panel & Banks & Days & Years & Falls & Rallies & Local\\
\midrule
Baoshang 2019 & 13 & 787 & 2016--2020 & 16 & 14 & 22 \\
COVID-19 2020 & 27 & 504 & 2019--2020 & 58 & 55 & 8 \\
Credit Suisse 2023 & 20 & 614 & 2021--2023 & 45 & 39 & 10 \\
Denmark 2008 & 11 & 451 & 2007--2009 & 6 & 27 & 38 \\
Denmark 2011 & 12 & 403 & 2010--2011 & 5 & 1 & 36 \\
Deutsche Bank 2016 & 18 & 754 & 2015--2017 & 6 & 13 & 2 \\
Home Capital 2017 & 9 & 801 & 2014--2018 & 7 & 7 & 5 \\
Italy 2019 & 16 & 619 & 2017--2020 & 18 & 20 & 13 \\
Japan 2003 & 21 & 522 & 2002--2004 & 15 & 21 & 12 \\
U.S.\ NYCB 2024 & 38 & 647 & 2022--2024 & 12 & 21 & 9 \\
U.S.\ Daiwa 1995 & 19 & 506 & 1995--1996 & 16 & 8 & 22 \\
U.S.\ GFC 2007--09 & 37 & 755 & 2006--2009 & 95 & 82 & 31 \\
U.S.\ LTCM 1998 & 20 & 504 & 1997--1999 & 15 & 21 & 12 \\
U.S.\ MF Global 2011 & 40 & 502 & 2011--2012 & 2 & 4 & 3 \\
U.S.\ Refco 2005 & 30 & 441 & 2004--2006 & 11 & 19 & 11 \\
U.S.\ regional 2009 & 29 & 503 & 2009--2010 & 0 & 1 & 5 \\
U.S.\ regional 2023 & 38 & 734 & 2021--2023 & 36 & 39 & 16 \\
U.S.\ regional 2025 & 20 & 378 & 2024--2025 & 12 & 20 & 2 \\
U.S.\ Sept.\ 11 2001 & 24 & 499 & 2000--2002 & 16 & 12 & 5 \\
Asia-Pacific 2017--19 & 25 & 783 & 2016--2020 & 19 & 6 & 39 \\
India 2012--2015 & 28 & 758 & 2012--2015 & 21 & 30 & 28 \\
India 2017--2020 & 30 & 736 & 2017--2020 & 36 & 24 & 54 \\
India 2023--2026 & 33 & 759 & 2023--2026 & 23 & 14 & 34 \\
\midrule
Total & & 13{,}960 & 1995--2026 & 490 & 498 & 417\\
\bottomrule
\end{tabular}
\tablenotes{Falls, rallies and local events are defined from returns alone (Section~\ref{sec:panels}); quiet days are the negatives. A panel enters the analysis of an event type only if its test half contains at least five such events.}
\end{table}

\subsection{Models and Training}
\label{sec:models}
Every model is a one-step forecaster: given each node's features on one day, it predicts them on the next, and attention is read from the trained model. For the server data each metric is a node with four features (value, 10-step mean, 10-step standard deviation, first difference), and the graph keeps each node's eight strongest training-period correlations; unless stated otherwise, models are single-head GATs of width 8 trained for 8 epochs, with 20 seeds on each machine. For the bank panels each bank is a node with the same four features computed from standardised returns; each panel is split in time, models are trained on its first half with fresh seeds for every test, and the common-mode direction needed for $\Delta_0$ is estimated from training-half events only. Larger models, other architectures and other activations are described where they are used.

\subsection{Readouts, Baselines, and Metrics}
\label{sec:emp}
For each run we score the divergence readout $d(t)$ and the mean attention entropy $H(t)$ of Section~\ref{sec:setting} against the event labels by AUROC, and report the mean, the standard deviation across seeds and the number of runs below 0.5; a run below 0.5 reads the events backwards. A run just below 0.5 and a run near 0 are counted alike, and an AUROC below 0.5 describes the ranking of days over a test half, not the behaviour of any single alarm. Comparisons with model-free statistics (a cross-sectional mean, PCA reconstruction error and an isolation forest) and with each model's own prediction error serve as baselines.

Three features of the design matter for interpretation. First, the quantity $\Delta_0$ is computed from each run's weights before any test data is scored, so its agreement with the direction of a run's response is a prediction and not a fit. Second, $\Delta_0$ is an approximation in both settings. For injected level shifts we use the steady-state change in the value and 10-step mean features and ignore the transient change in the standard-deviation and difference features; for the bank panels the direction is the average training-half event, which also averages over events of somewhat different shape. Third, runs from the same panel or machine share data and are not independent, so we report intervals that resample whole panels or machines where it matters. Resampling whole panels does not remove the dependence between panels that overlap in time and share banks.

\subsection{Preregistration}
\label{sec:preregdesign}
Discovery experiments on six server machines (Section~\ref{sec:discovery}) generated the hypotheses. For each of the six prospective studies, predictions and pass criteria were written down and timestamped before the models concerned were trained. The files were recorded locally and were not posted on a public registry, so the timestamps are not independently certified. Each later file was written after the outcomes of the earlier ones were known, and the third to sixth reuse the bank-stock panels of the second. Six preregistration files were written, covering fresh server machines (Section~\ref{sec:prereg}), bank-stock panels (Section~\ref{sec:real}), larger models, heads and MTAD-GAT, smooth activations and the reference gap, realistic-scale models (Section~\ref{sec:robust}), and the removal of layer normalisation (Section~\ref{sec:mech}). An amendment reducing the seeds of the fifth from ten to five for reasons of compute was written before any of its output was examined. Appendix~\ref{app:prereg} lists every prediction and outcome. Analyses not listed in any preregistration, including the baselines, the GDN study and the training-dynamics study, are labelled exploratory.

\section{Results}
\label{sec:results}

\subsection{Shared Shifts Split Training Runs, Local Shifts Rarely Do}
\label{sec:discovery}
\begin{figure}[t!]
\centering
\includegraphics[width=\textwidth]{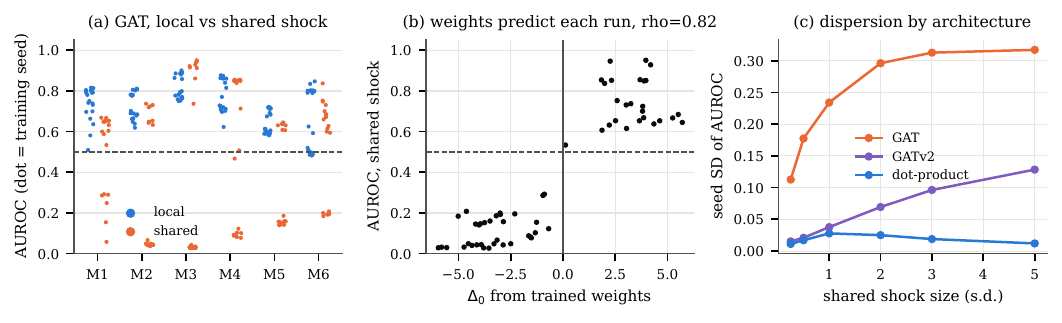}
\caption{Discovery experiments (SMD). (a) Divergence-readout AUROC of every training run, local versus shared shifts of equal per-metric size. (b) AUROC under a shared shift against $\Delta_0$ computed from each run's weights (60 runs). (c) Seed standard deviation of AUROC against shift size, by architecture.}
\label{fig:discovery}
\end{figure}

\begin{table}[t!]
\centering\small
\caption{Discovery: shared versus local shifts of equal per-metric size, GAT, SMD (6 machines $\times$ 20 seeds).}
\label{tab:disc}
\begin{tabular}{@{}lcccccc@{}}
\toprule
& \multicolumn{3}{c}{Divergence readout} & \multicolumn{3}{c}{Prediction error}\\
\cmidrule(lr){2-4}\cmidrule(lr){5-7}
Shift & AUROC & Seed SD & Runs $<0.5$ & AUROC & Seed SD & Runs $<0.5$\\
\midrule
Local level & 0.732 & 0.082 & 4 & 0.746 & 0.020 & 0\\
Shared level & 0.438 & 0.304 & 56 & 0.772 & 0.082 & 5\\
Local volatility & 0.662 & 0.075 & 5 & 0.833 & 0.019 & 0\\
Shared volatility & 0.333 & 0.178 & 92 & 0.888 & 0.047 & 3\\
\bottomrule
\end{tabular}
\tablenotes{Seed SD is the standard deviation of AUROC across training runs. Runs $<0.5$ counts the runs, of 120, that read the events backwards.}
\end{table}

\textbf{Shared shifts split runs; local ones rarely do.} Table~\ref{tab:disc} compares shared and local shifts of equal per-metric size. Under local shifts the divergence readout scores 0.732 on average with a seed standard deviation of 0.082 and 4 of 120 runs below 0.5; under shared shifts of the same per-metric size it scores 0.438 with a standard deviation of 0.304 and 56 runs below 0.5 (Figure~\ref{fig:discovery}a). On one machine the runs span 0.03 to 0.95. Under a shared volatility burst, 92 of 120 runs fall below 0.5. Prediction error of the same checkpoints stays between 0.75 and 0.89. The split is therefore specific to the attention readout relative to the prediction-error ranking; this comparison does not establish equal forecasting errors.

\textbf{The weights predict the direction.} $\Delta_0$ from the weights predicts each run's AUROC with a Spearman correlation of 0.82 across 60 runs; runs with $\Delta_0<0$ average 0.11 and runs with $\Delta_0\ge0$ average 0.74 (Figure~\ref{fig:discovery}b). Our initial hypothesis was that runs with $\Delta_0\ge0$ would be blind; the data showed detection versus inversion instead, which led to Theorem~\ref{thm:entropy}. Receiver by receiver, the 29 receivers whose pre-activations did not cross the kink changed their divergence 37 times less than the 1{,}881 that did. This is consistent with Proposition~\ref{prop:cancel} but is not an exact test of it, since a receiver whose scores straddle the kink can change without any crossing.

\textbf{Architectures and shift size.} Seed dispersion under shared shifts is 0.304 for GAT, 0.096 for GATv2 and 0.019 for dot-product attention on SMD, and 0.352, 0.097 and 0.004 on a second dataset, PSM~\citep{abdulaal2021}. Across shift sizes from 0.25 to 5 standard deviations, GAT dispersion rises and plateaus near 0.32, while dot-product AUROC rises smoothly from 0.53 to 0.95 (Figure~\ref{fig:discovery}c). This is consistent with Proposition~\ref{prop:dot} for a single layer, although the proposition concerns a different divergence and the smooth rise is an empirical observation. Width does not remove the split: at widths 8, 32 and 64 the dispersion under shared shifts is 0.34 to 0.37, against 0.05 to 0.07 under local ones; four heads halve it, and two layers of four heads reduce it to 0.06 but leave the readout near chance (Table~\ref{tab:scale}). Larger and deeper models are tested on real data in Section~\ref{sec:robust}.

\begin{table}[t!]
\centering\small
\caption{Width, heads and depth for additive attention, SMD (3 machines $\times$ 10 seeds), shared and local shifts of 3 s.d.}
\label{tab:scale}
\resizebox{\textwidth}{!}{\begin{tabular}{@{}lccccc@{}}
\toprule
Model & AUROC (shared) & Seed SD (shared) & Runs $<0.5$ & Seed SD (local) & Prediction AUROC\\
\midrule
Width 8 & 0.548 & 0.338 & 10/30 & 0.073 & 0.781\\
Width 32 & 0.364 & 0.369 & 17/30 & 0.059 & 0.730\\
Width 64 & 0.562 & 0.352 & 9/30 & 0.049 & 0.730\\
Width 32, 4 heads & 0.465 & 0.178 & 12/30 & 0.044 & 0.745\\
Width 32, 4 heads, 2 layers & 0.510 & 0.061 & 15/30 & 0.075 & 0.756\\
Dot-product, width 32, 4 heads, 2 layers & 0.875 & 0.041 & 0/30 & 0.047 & 0.847\\
\bottomrule
\end{tabular}}
\tablenotes{Runs $<0.5$ counts the runs, of 30, whose divergence readout reads shared shifts backwards. Prediction AUROC is that of each model's own prediction error.}
\end{table}

\subsection{The Weights Predict the Direction on Fresh Machines}
\label{sec:prereg}
Before loading any of the data below, we wrote five predictions with explicit success criteria and recorded them (Section~\ref{sec:preregdesign}). The test used six SMD machines and training seeds never used before, plus PSM, with the discovery design held fixed: 140 runs per architecture. Table~\ref{tab:prereg} reports the outcome of each prediction as specified.

\begin{table}[t!]
\centering\footnotesize
\caption{Preregistered predictions on fresh units (six SMD machines and PSM, 20 seeds each).}
\label{tab:prereg}
\begin{tabular}{@{}p{6.2cm}p{4.8cm}c@{}}
\toprule
Prediction (criterion) & Result & Outcome\\
\midrule
P1. $\operatorname{sign}(\Delta_0)$ classifies whether the divergence readout's AUROC exceeds 0.5 (accuracy $\ge0.80$) \emph{and} pooled Spearman$(\Delta_0,\mathrm{AUROC})>0.5$, $p<0.01$ & Accuracy 139/140 = 0.993 (95\% CI [0.961, 0.999]); pooled Spearman 0.455 ($p=8\times10^{-9}$) & Fail\\
P2. $|\mathrm{AUROC}-0.5|\ge0.25$ in a majority of GAT runs, and entropy oriented by $\operatorname{sign}(\Delta_0)$ has mean AUROC $>0.70$ & 76.4\% of runs; oriented entropy 0.851 & Pass\\
P3. Seed SD ordered GAT $>$ GATv2 $>$ dot-product on average; GAT $>$ dot-product on every unit & 0.221 $>$ 0.137 $>$ 0.011; every unit & Pass\\
P4. GAT seed SD larger under shared than local shifts on $\ge5$ of 6 machines & 6 of 6 & Pass\\
P5. On real labelled anomalies, GAT seed SD larger on segments where $\ge50\%$ of metrics have $|z|>2$ than on other segments & 0.047 versus 0.113 & Fail\\
\bottomrule
\end{tabular}
\tablenotes{All five predictions are reported as specified. The 95\% interval for P1 is a Wilson interval over runs and does not account for the clustering of runs within the seven units. The verdict on P1 is kept although its second criterion was badly specified (Section~\ref{sec:prereg}).}
\end{table}

\begin{figure}[t!]
\centering
\includegraphics[width=\textwidth]{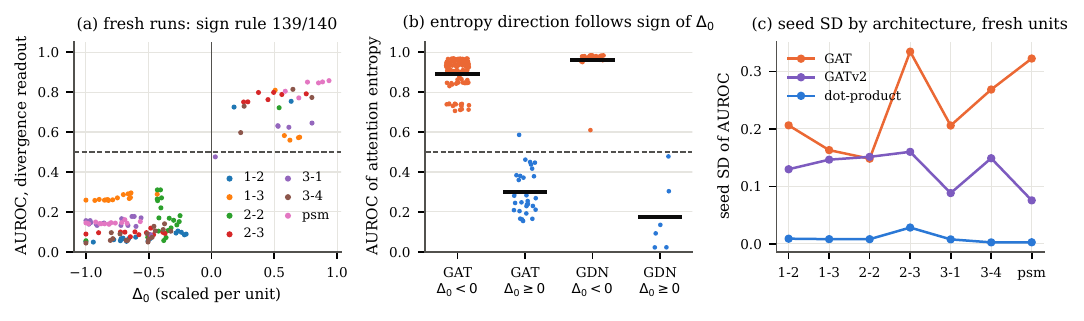}
\caption{Preregistered confirmation and GDN. (a) Divergence-readout AUROC against $\Delta_0$ for 140 fresh GAT runs. (b) AUROC of attention entropy split by $\operatorname{sign}(\Delta_0)$, for the fresh GAT runs and for GDN (30 runs): entropy rises when $\Delta_0<0$ and falls when $\Delta_0\ge0$. (c) Seed SD of the divergence readout by architecture on each fresh unit.}
\label{fig:confirm}
\end{figure}

\textbf{The direction is identified by the weights.} The sign rule classified 139 of 140 fresh runs (Figure~\ref{fig:confirm}a). The runs share data within each of the seven units, so the binomial interval in Table~\ref{tab:prereg} overstates the precision; at the level of units, every unit had at least 19 of its 20 runs classified correctly. P1 nevertheless fails on its second criterion: the pooled rank correlation is 0.455. In our post hoc reading the compound criterion was badly specified: a rank correlation pooled across units whose $\Delta_0$ scales differ (within units it ranged from 0.09 to 0.90, and on the unit with 0.09, 19 of 20 runs had $\Delta_0<0$) does not test the claim, while classification accuracy does. We report P1 as failed, as registered, and dropped the pooled correlation from later preregistrations. Under shared shifts the GAT readout averaged 0.264, and 111 of 140 runs fell below 0.5, against 8.3 expected if shared shifts behaved like local ones; most runs were far from chance in one direction or the other, and orienting entropy by $\operatorname{sign}(\Delta_0)$ recovered an AUROC of 0.851 (P2).

\textbf{Architectures.} The ordering held on average and GAT exceeded dot-product attention on every unit (P3, Figure~\ref{fig:confirm}c), although on one machine GATv2 marginally exceeded GAT; dot-product attention averaged 0.952 with no run below 0.5.

\textbf{Real anomalies.} P5 failed in the opposite direction: on real anomalies that move many metrics, GAT dispersion was lower (0.047) than on other anomalies (0.113). Theorem~\ref{thm:entropy} concerns a common-mode shift, in which every node moves by the same amount; an anomaly in which half the metrics deviate by different amounts is not one, and these server data supplied no real common-mode events. Section~\ref{sec:real} therefore turns to market-wide moves.

\begin{table}[t!]
\centering\small
\caption{Fresh units: mean AUROC of readouts and baselines.}
\label{tab:base}
\resizebox{\textwidth}{!}{\begin{tabular}{@{}lcccccccc@{}}
\toprule
Condition & CS mean & iForest & PCA & GAT $d$ & GATv2 $d$ & Dot $d$ & GAT pred. & Dot pred.\\
\midrule
Shared injected & 0.999 & 0.999 & 0.869 & 0.264 & 0.608 & 0.952 & 0.711 & 0.808\\
Local injected & 0.575 & 0.824 & 0.846 & 0.692 & 0.902 & 0.799 & 0.749 & 0.684\\
Real, all & 0.684 & 0.741 & 0.765 & 0.668 & 0.773 & 0.743 & 0.802 & 0.758\\
Real, many-metric & 0.830 & 0.951 & 0.898 & 0.744 & 0.928 & 0.879 & 0.894 & 0.852\\
Real, other & 0.658 & 0.709 & 0.748 & 0.634 & 0.746 & 0.730 & 0.793 & 0.753\\
\bottomrule
\end{tabular}}
\tablenotes{CS mean is the cross-sectional mean, iForest an isolation forest and PCA the PCA reconstruction error; $d$ is the divergence readout and pred.\ the model's own prediction error. Real-anomaly segments are split by the preregistered rule of P5.}
\end{table}

\textbf{Baselines.} A cross-sectional mean detects injected shared shifts with AUROC 0.999 and an isolation forest with 0.999, while on all real anomalies they score 0.684 and 0.741, against 0.802 for GAT prediction error and 0.668 to 0.773 for the attention readouts (Table~\ref{tab:base}). The difficulty we document is therefore one of reading attention, not of detecting common-mode shifts.

\subsection{Real Market-Wide Moves}
\label{sec:real}
Server data contained no recognisable common-mode events (P5); markets do. We therefore preregistered a second test on the bank-stock panels of Section~\ref{sec:panels}, with 20 fresh seeds per architecture. One panel had too few events and was excluded by rule, leaving 3{,}660 runs. The 3{,}660 count evaluations of a model on an event type: $(21+20+20)$ eligible panel--event-type pairs, for falls, rallies and local events, times 20 seeds and 3 architectures. Predictions that compare falls with rallies use the 20 panels eligible for both, and predictions about falls alone use the 21 eligible for falls. Table~\ref{tab:real} reports the six predictions.

\begin{table}[t!]
\centering\footnotesize
\caption{Preregistered predictions on real market-wide moves (22 bank-stock panels, 20 seeds per architecture).}
\label{tab:real}
\begin{tabular}{@{}p{6.2cm}p{4.8cm}c@{}}
\toprule
Prediction (criterion) & Result & Outcome\\
\midrule
R1. $\operatorname{sign}(\Delta_0)$ classifies whether GAT's divergence AUROC exceeds 0.5, for falls and for rallies (accuracy $\ge0.75$ each) & 0.825 (falls) and 0.785 (rallies), 400 runs each; pooled Spearman 0.69 and 0.76 & Pass\\
R2. Runs whose $\Delta_0$ changes sign between falls and rallies read them on opposite sides of 0.5 ($\ge65\%$) & 64.0\% of 200 runs (32.0\% when the sign does not change) & Fail\\
R3. Entropy oriented by $\operatorname{sign}(\Delta_0)$ has mean AUROC $>0.65$ for falls and rallies & 0.636 and 0.635 (unoriented 0.43) & Fail\\
R4. GAT seed SD on falls exceeds dot-product's on $\ge75\%$ of panels & 21 of 21 (0.183 against 0.030) & Pass\\
R5. GAT seed SD larger on falls than on local events on most panels & 16 of 19 (0.180 against 0.101) & Pass\\
R6. Orienting by $\operatorname{sign}(\Delta_0)$ lowers seed SD on falls & 0.137 against 0.185 & Pass\\
\bottomrule
\end{tabular}
\tablenotes{One of the 23 panels had too few events and was excluded by rule. Panels enter each prediction only if their test half contains at least five events of the type concerned.}
\end{table}

\begin{figure}[t!]
\centering
\includegraphics[width=\textwidth]{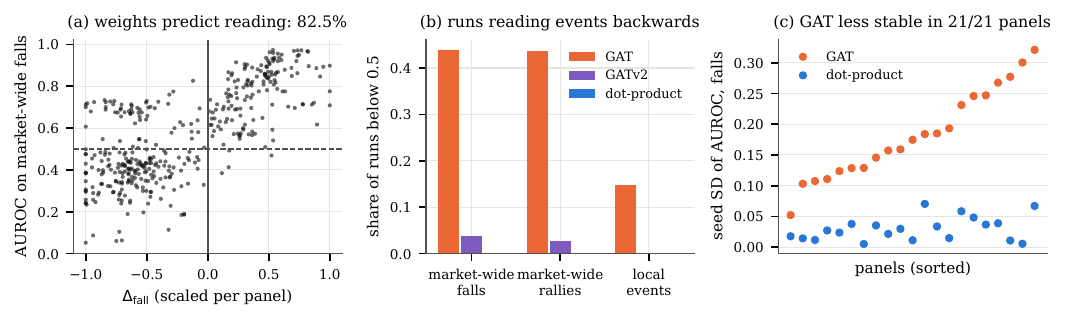}
\caption{Real market-wide moves in bank-stock panels (preregistered). (a) AUROC of each GAT run on market-wide falls against $\Delta_0$ for the training-half fall direction (400 runs). (b) Share of runs whose divergence readout scores below 0.5, by event type and architecture. (c) Seed SD of the divergence readout on falls, per panel.}
\label{fig:real}
\end{figure}

\textbf{The weights predict how real moves are read.} The sign of $\Delta_0$ classified whether a GAT run's divergence readout detected or inverted real market-wide falls in 82.5\% of 400 runs, and rallies in 78.5\% (R1, Figure~\ref{fig:real}a). In all, 43.8\% of GAT runs read market-wide falls backwards, and 43.8\% read rallies backwards, against 14.8\% for local events; for GATv2 the shares are 3.8\%, 2.8\% and none, and for dot-product attention none in any case (Figure~\ref{fig:real}b). Dot-product attention's divergence readout scored 0.83 on falls, against 0.58 for GAT. GAT was less stable than dot-product attention on every eligible panel (R4) and less stable on market-wide than on local events on 16 of 19 (R5).

\textbf{Two predictions missed their thresholds narrowly.} A fall and a rally shift features in roughly opposite directions, so runs whose $\Delta_0$ changes sign between them should read one correctly and the other backwards. This held in 64.0\% of such runs, against a criterion of 65\% (R2), and in 32.0\% of runs whose sign did not change. Orienting entropy by $\operatorname{sign}(\Delta_0)$ raised its AUROC from 0.43 to 0.64, against 0.65 (R3), and reduced seed dispersion on falls from 0.185 to 0.137 (R6), though less than using dot-product attention did (0.030).

\subsection{Robustness: Architecture, Activation, and Scale}
\label{sec:robust}
\textbf{Baselines, clustering and event definitions (exploratory).} Three checks address how much the sign rule's accuracy really says. First, an oracle baseline that guessed the most common outcome within each panel, using that panel's actual results and therefore not available prospectively, would score 0.703 on falls and 0.698 on rallies for GAT, against 0.825 and 0.785 for the sign of $\Delta_0$; for entropy with ELU and softplus attention the corresponding figures are 0.655 and 0.705, against 0.890 and 0.905, and on fresh server machines 0.793 against 0.993. The sign of $\Delta_0$ also varies across runs within every panel, so it identifies which run will behave which way, not only which panel. Second, resampling whole panels gives 95\% intervals of [0.720, 0.920] for GAT on falls, [0.690, 0.865] on rallies, [0.815, 0.955] for ELU on falls and [0.735, 0.895] for ELU on rallies; the preregistered criterion of 0.75 was met by the point estimates, but with 20 eligible panels the intervals for R1 and T3 do not exclude accuracies below it. Third, the definition of a market-wide move matters little: across thresholds from $-0.75$ to $-1.5$ standard deviations and same-direction shares from 70\% to 90\%, the sign rule's accuracy stayed between 0.754 and 0.835 for falls and between 0.762 and 0.819 for rallies, and GAT read between 37\% and 48\% of such moves backwards. The strictest threshold left only 12 to 13 eligible panels and gave the lowest accuracies.

\textbf{Scale, heads and MTAD-GAT (third preregistration).} We then preregistered six predictions for larger models on the same panels and events, with fresh seeds (ten per model, 220 runs each): a width-64 GAT (eight times wider), a four-head width-64 GAT with one and with two layers, a dot-product control of the same size, and an MTAD-GAT-style forecaster~\citep{zhao2020} with its convolution, feature-oriented and time-oriented additive attention and GRU, without the reconstruction branch (Table~\ref{tab:scalereal}). Width does not remove the effect: 47.6\% of width-64 GAT runs read market-wide falls backwards and 49.5\% read rallies backwards, against 18.5\% for local events, and the sign rule classified 78.5\% and 74.5\% of runs, so S1 missed its 75\% criterion on rallies. Across heads, the rule held for 83.5\% of 800 individual heads, and the head-averaged AUROC on falls rose with the share of heads with $\Delta_0\ge0$, from 0.61 with one of four to 0.67, 0.74 and 0.81 with two, three and four. Multiple heads therefore dilute the effect by averaging heads of opposite sign rather than removing it. MTAD-GAT's first layer is a convolution that mixes channels, so a common-mode shift reaches its attention as a different shift for each node, which Proposition~\ref{prop:cancel} does not cover; we predicted it would read falls backwards less often than a plain GAT, and it did so in 14.8\% of runs, against 47.6\%. The dot-product control did so in 0.5\%.

\begin{table}[t!]
\centering\footnotesize
\caption{Preregistrations three to five on real market-wide moves (22 bank-stock panels, fresh seeds for each).}
\label{tab:scalereal}\label{tab:prereg4}\label{tab:prereg5}
\begin{tabular}{@{}p{6.2cm}p{4.8cm}c@{}}
\toprule
Prediction (criterion) & Result & Outcome\\
\midrule
\multicolumn{3}{@{}l}{\emph{Third: larger models, heads and MTAD-GAT (10 seeds per model)}}\\
S1. Width-64 GAT: sign rule accuracy $\ge0.75$ for falls and rallies & 0.785 and 0.745 & Fail\\
S2. Four-head GAT: sign rule per head $\ge0.75$ & 0.835 over 800 heads & Pass\\
S3. Head-averaged AUROC rises with share of heads with $\Delta_0\ge0$ (Spearman $>0.3$) & 0.328; AUROC 0.61, 0.67, 0.74, 0.81 & Pass\\
S4. Two-layer four-head GAT reads falls backwards more often than local events & 11.4\% against 1.0\% & Pass\\
S5. MTAD-GAT reads falls backwards less often than the width-64 GAT & 14.8\% against 47.6\% & Pass\\
S6. Dot-product control reads falls backwards in at most 5\% of runs & 0.5\% & Pass\\
\midrule
\multicolumn{3}{@{}l}{\emph{Fourth: smooth activations and the reference gap (10 seeds per activation)}}\\
T1. ELU attention: $\operatorname{sign}(\Delta_0)$ predicts direction of entropy change on falls ($\ge0.75$) & 0.890 & Pass\\
T2. Softplus attention: the same ($\ge0.75$) & 0.905 & Pass\\
T3. ELU attention: the same on rallies ($\ge0.75$) & 0.820 & Pass\\
J1. Flattening LeakyReLU runs: Spearman(gap, divergence AUROC) $<-0.2$ & $+0.07$ & Fail\\
J2. Flattening runs invert more often when the gap is above the median & 96.4\% against 96.6\% & Fail\\
\midrule
\multicolumn{3}{@{}l}{\emph{Fifth: realistic scale, 3 blocks $\times$ 8 heads $\times$ 256 (5 seeds per model)}}\\
L1. GAT-L: per-head sign rule for divergence ($\ge0.75$) & 0.699 over 800 heads & Fail\\
L2. GAT-L: per-head direction of entropy change ($\ge0.75$) & 0.689 & Fail\\
L3. Head-averaged AUROC rises with share of heads with $\Delta_0\ge0$ (Spearman $>0.3$) & 0.453 & Pass\\
L4. GAT-L reads falls backwards more often than local events & 14.3\% against 0.0\% & Pass\\
L5. GT-L reads falls backwards in at most 5\% of runs & 17.1\% & Fail\\
\bottomrule
\end{tabular}
\tablenotes{GAT-L and GT-L have three blocks of eight-head attention of width 256 with residual connections, layer normalisation and feed-forward layers; GAT-L uses additive and GT-L dot-product attention. The seed count of the fifth preregistration was reduced from ten to five by an amendment written before any output was examined.}
\end{table}

\textbf{Smooth activations and the reference (fourth preregistration).} To test Theorem~\ref{thm:entropy} where it is the operative mechanism, we preregistered five further predictions on the same panels with fresh seeds, using single-head attention scored through LeakyReLU, ELU or softplus (220 runs each; Table~\ref{tab:prereg4}). With ELU, the sign of $\Delta_0$ predicted whether attention entropy rose or fell on market-wide falls in 89.0\% of runs and on rallies in 82.0\%; with softplus, on falls in 90.5\%. With LeakyReLU the corresponding figures were 85.5\% and 76.0\%. We also predicted, from Proposition~\ref{prop:ref}, that among runs whose attention flattens, a larger gap between the reference's entropy and a typical day's would make inversion more likely. Both predictions failed as specified. J2 failed at a ceiling: 96\% of flattening LeakyReLU runs inverted the readout, whether their gap was above or below the median (96.4\% against 96.6\%), so there was almost no variation in inversion for the gap to explain. The ceiling does not explain J1, which concerns the continuous AUROC: AUROCs can vary widely among runs that all invert, and the gap did not predict them (Spearman $+0.07$). The near-universal inversion of flattening runs is consistent with the condition of Proposition~\ref{prop:jsd}(b) but does not establish it, since that condition is sufficient and not necessary. Proposition~\ref{prop:ref} says nothing about the size of the move toward the reference, so predicting a relationship between gap and inversion went beyond what it licenses.

\textbf{Realistic scale (fifth preregistration).} Finally we preregistered five predictions for models of a size used in practice: three blocks of eight-head attention of width 256 with residual connections, layer normalisation and feed-forward layers, either additive (GAT-L) or dot-product (a graph transformer of the same size, GT-L), trained with five fresh seeds on the same panels (Table~\ref{tab:prereg5}). Two deviations are declared: the seed count was reduced from ten to five for reasons of compute by an amendment written before any output was examined, and one panel without enough events of any type was not run, as it could not enter any analysis. At this scale the weight-based prediction weakens. For individual first-block heads, the sign of $\Delta_0$ predicted the direction of the divergence readout in 69.9\% of 800 heads and the direction of entropy change in 68.9\%, well above chance but below the 75\% criterion. The head-averaged readout again improved with the share of heads with $\Delta_0\ge0$ (Spearman 0.45), and GAT-L read market-wide falls backwards in 14.3\% of runs, against none for local events. The architectural contrast did not survive: the same-size graph transformer read market-wide falls backwards in 17.1\% of runs, and its seed dispersion was similar to GAT-L's (0.082 against 0.096). Proposition~\ref{prop:dot} concerns a single dot-product layer acting on a shift shared by all nodes; after residual connections and normalisation, later blocks no longer receive such a shift, and Proposition~\ref{prop:ref} applies to attention of any form. The clean separation between additive and dot-product attention reported above therefore holds for shallow models and not, in our tests, for deep ones.

\subsection{Mechanisms Behind the Reversals}
\label{sec:mech}
\textbf{Where the deep reversals come from (exploratory).} We retrained the 18 GT-L runs that read falls backwards and 32 runs from the same panels that did not; all reproduced their recorded AUROC exactly. The reversals do not come from the first block, which receives the common-mode shift intact: its readout detected falls in 49 of the 50 runs (mean AUROC 0.81 in reversed runs, 0.86 in the others) and its attention sharpened in every run. The second and third blocks read falls backwards in all 18 reversed runs and in 91\% to 94\% of the others, and their attention flattened in 94\% to 100\% of reversed runs. The overall readout averages these, and in these runs the later blocks' flattening coincided with a falling divergence, which Proposition~\ref{prop:jsd} permits but does not guarantee. What each block receives suggests why. On fall days 83\% to 87\% of the change in every block's input is shared across banks. In the first block it enlarges queries and keys about threefold and spreads attention scores 2.6-fold, so attention sharpens. After the residual connection and layer normalisation the enlargement is gone (query--key size ratio 0.99 in the second block), and what remains makes banks' representations more alike: their spread around the cross-bank mean contracts by 15\% and the spread of attention scores by 16\%, in 90\% of runs, so attention flattens. The more a later block's scores contract, the more strongly its readout reverses (Spearman 0.66 and 0.70). A first-order dot-product analogue of $\Delta_0$ computed from first-block weights did not predict the direction of individual heads (47\%), although it ranked them (Spearman 0.48). These measurements suggest that normalisation turns a shift that sharpens the first block into a homogenisation that flattens the later ones; we tested this by intervention.

\textbf{Removing layer normalisation (sixth preregistration).} We retrained the same 50 runs with the same seeds after removing both layer normalisations in every block, and preregistered three predictions. All three passed. Without normalisation no run read market-wide falls backwards, against 18 of 50 with it, and none of the 18 reversed runs still reversed. The attention scores of the second and third blocks spread out on fall days instead of contracting (median ratio 2.24 and 2.26, against 0.84 and 0.85), their readouts detected falls (AUROC 0.83 and 0.82, against 0.27), and the mean overall AUROC rose from 0.57 to 0.84. Banks' representations still became more alike without normalisation (spread ratio about 0.80), but the growth in size that the shock produces survived and dominated, so attention sharpened as in the first block. The results are therefore consistent with normalisation producing the reversal by stripping away that growth and leaving only the homogenisation. Two caveats apply: retraining without normalisation also changes the optimisation path and the learned weights, and the runs cover one architecture and were selected because they reversed. Reading attention from the first block alone would have avoided 17 of the 18 reversals, which suggests a simple check, to be confirmed on runs that were not selected for reversing.

\textbf{A published architecture.}\label{sec:gdn} GDN~\citep{deng2021} scores pairs additively through LeakyReLU from $g_i=v_i\oplus Wx_i$, with learned sensor embeddings $v_i$, and uses attention to explain anomalies. We reimplemented it at its published configuration (64-dimensional embeddings, $k=15$, window 5), with ten seeds on each of three fresh machines and $\Delta_0=(a^x_i+a^x_j)^\top W\mathbf 1$. The entropy direction matched the sign rule in both cases: entropy rose for the 24 runs with $\Delta_0<0$ (AUROC 0.959) and fell for the six with $\Delta_0\ge0$ (0.176). The divergence readout did not invert (0.849, no run below 0.5): in our reading, the embeddings make GDN's reference attention sharp, so both flattening and sharpening move away from it, a case in which the condition of Proposition~\ref{prop:jsd}(b) need not hold.

\textbf{How training selects the sign.}\label{sec:groups} The vector $(a_1+a_2)^\top W$ forms two mirror-image groups across seeds, with two to five of ten runs in the smaller group on each machine. Its sign matched the final sign in 50 to 60\% of runs at steps 0 to 5 and in all runs from step 20 of about 190, and the same initial weights with a different data order reached the same group in 85\% of 60 cases. The groups fit the data about equally well (median relative difference in training loss 2.9\%, largest 5.4\%, with no consistent winner), an instance of underspecification~\citep{damour2022}, and they are not separate basins: loss barriers along linear interpolation within groups (0.06 to 0.17) are as large as those between them (0.12)~\citep{entezari2022}.

\subsection{The Banking Case}
\label{sec:bank}
We first saw the effect in an 84-parameter frozen-graph GAT reading 20-day features of bank stocks, developed on four crises and evaluated on six U.S.\ crises whose list was fixed before any price was downloaded. Its divergence readout scored 0.835 on its development crises and 0.471 on the pre-specified ones. The two figures are aggregated differently: 0.835 is the development study's aggregate AUROC, whereas 0.471 is the mean of the ten seeds' AUROCs; the development study's archive also reports a seed-mean AUROC of 0.854, but its per-seed values were not retained, so a like-for-like comparison cannot be verified; the gap is large under either figure. In addition, its ten seeds disagreed sharply: the per-crisis seed standard deviation averaged 0.092, at least one seed fell below 0.5 in 10 of 14 crises, and on Italy 2019 the seeds spanned 0.116 to 0.997. Nine checkpoints share one weight pattern and the tenth its mirror image. Taking the event-day shift as the shock direction, the mirrored checkpoint is the only one with $\Delta_0>0$ on Italy 2019 and scores 0.997, while the nine with $\Delta_0<0$ score 0.116 to 0.139. Neither group is better overall: the mirrored checkpoint beats the others' median in 7 of 14 crises. Across crises and checkpoints, those with $\Delta_0<0$ average 0.399 and those with $\Delta_0\ge0$ 0.677, with the GFC and Denmark 2008 as exceptions. Because the shock direction is estimated from labelled days, this explains outcomes rather than predicting them; a direction fixed in advance separates nothing (0.506 against 0.526), since crises differ in direction. On the same checkpoints, prediction error had a seed standard deviation of 0.028, against 0.092, and scored 0.816 on the pre-specified crises, better in all six, but 0.560 on six later crises, better in only three; that comparison was made after the pre-specified crises had been seen.

\begin{figure}[t!]
\centering
\includegraphics[width=\textwidth]{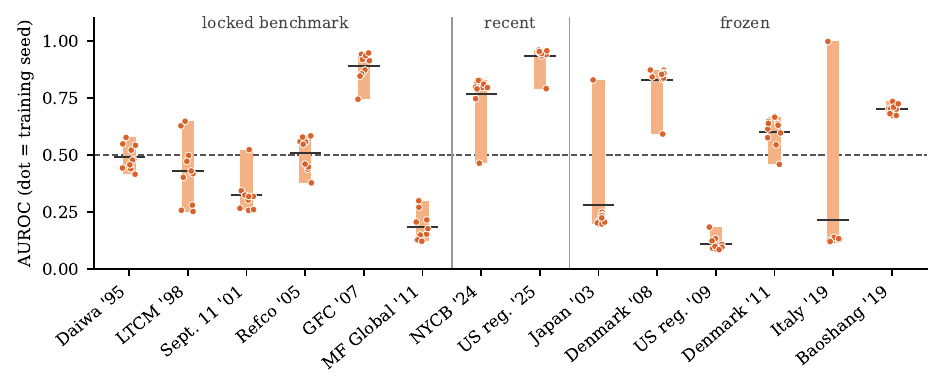}
\caption{Banking crises: AUROC of the GAT divergence readout for each of ten training seeds (dots) on each of 14 crises, grouped into the six pre-specified benchmark crises, two recent holdouts and six panels fixed in advance. Bars span the seeds, horizontal lines mark the seed mean, and the dashed line marks 0.5.}
\label{fig:bank}
\end{figure}

\textbf{Protocol.} Panels contain the largest listed banks of a region, with daily prices from public sources. Positives are trading days within 10 days of a dated public announcement of a failure, resolution or official support, and negatives are days more than 30 days from every event. Tiers: four development crises; six U.S.\ crises (1995--2011) fixed before any price download; two recent holdouts; six further panels in four regions, fixed in advance and scored once. Crisis-level comparisons use exact sign-flip tests. Across the 19 historical cases of the earlier banking study, missing prices are filled only by carrying the last observation forward for at most two days, which affected 5 of 255{,}103 instrument-days; the full-sample fills that remain in the feature code are never triggered, because a gap that the causal fill cannot close stops the pipeline. Figure~\ref{fig:bank} shows every seed on every crisis. A separately designed relational network (CARN), which scores each bank by the residual of a prediction from its peers, reading same-day features beat the GAT's divergence readout in a preregistered test on the pre-specified crises (0.883 against 0.471, six of six, Holm-adjusted $p=0.047$), but a Ridge regression on its inputs matched it (0.902), and its advantage was not confirmed on the panels fixed in advance (three of six, $p=0.17$).

\subsection{Distributional robustness and controlled perturbations}
\label{sec:followup}
The shallow bank-panel results of Section~\ref{sec:real} permit a decomposition of uncertainty across seeds and panels. For market-wide falls, Table~\ref{tab:tail} reports the empirical lower decile, the mean loss $1-\mathrm{AUROC}$ in the worst decile, and the equally weighted mean of within-panel population variances. These are descriptive statistics over 420 runs per architecture on 21 eligible panels, not independent samples of markets. The much larger within-panel variance for GAT indicates that its poor lower tail is not solely attributable to differences between markets.
\begin{table}[t!]
\centering\small
\caption{Distributional robustness of shallow attention readouts on market-wide falls.}\label{tab:tail}
\begin{tabular}{lrrrr}\toprule
Architecture & Mean AUROC & Lower decile & Tail loss & Within-panel variance\\\midrule
GAT & .5794 & .3063 & .7654 & .03662\\
GATv2 & .7364 & .5816 & .5087 & .00812\\
Dot-product & .8265 & .7298 & .3114 & .00116\\\bottomrule
\end{tabular}
\end{table}

In an exploratory extension, we trained 18 deep models (GAT-L and GT-L, three seeds each on Denmark 2011, Italy 2019 and Japan 2003) for 50 epochs with the width, heads and blocks of Section~\ref{sec:robust}. The last test observation was excluded to align forecasting targets. For each fitted model we evaluated eight directions at four perturbation norms and three commonality levels, with and without bypassing both normalisation operations in every block. The perturbations combine orthogonal unit Frobenius norm common and heterogeneous components as $U=r(\sqrt{\kappa}U_c+\sqrt{1-\kappa}U_\perp)$, so $\|U\|_F=r$. We compare attention with the unperturbed forward pass in the same normalisation condition. Directions are matched across conditions.

\begin{table}[t!]
\centering\small
\caption{Deep attention sensitivity at fixed perturbation norm 6, third block. Entries are mean total variation over panels, seeds and directions with normalisation enabled.}\label{tab:energy}
\begin{tabular}{lrrr}\toprule
Architecture & $\kappa=0$ & $\kappa=.5$ & $\kappa=1$\\\midrule
GAT-L & .0873 & .0680 & .0425\\
GT-L & .5840 & .5393 & .4422\\\bottomrule
\end{tabular}
\end{table}
The controlled comparison (Table~\ref{tab:energy}) separates commonality from total energy, which the server injections of Section~\ref{sec:server} do not. All nine fitted models of each architecture show decreasing direction-averaged sensitivity across the three commonality levels. GAT-L is less sensitive in absolute terms but has three inverted event rankings among nine runs, compared with none for GT-L in this small sample. The ordering is specific to this sample: in the preregistered deep experiments both families reversed (Section~\ref{sec:robust}).

Forecasting accuracy does not determine the attention readout. In the Japan panel, two GAT-L seeds have test MSE 0.5782 and 0.5775 but attention AUROC 0.786 and 0.295. A circular block bootstrap with 20{,}000 draws and Bonferroni adjustment across 18 seed-pair contrasts gives an interval of $[-0.036,0.045]$ for the MSE difference at block length 20, and $[-0.038,0.043]$ and $[-0.033,0.037]$ at lengths 10 and 40. Conditional on the fitted models, the two forecasting errors cannot be distinguished statistically, while the attention readouts rank the same events in opposite directions.

At norm 12 and $\kappa=1$, third-block representation dispersion with and without normalisation is .274 versus 1.025 for GAT-L and .307 versus 1.067 for GT-L. The corresponding total variation sensitivities are .063 versus .060 and .562 versus .609. Dispersion is lower in all 18 fitted models; sensitivity decreases in three of nine GAT-L and eight of nine GT-L models. The bypass switches off every normalisation operation in both the baseline and the perturbed forward pass, so it measures the joint effect of normalisation and does not isolate a single layer. Proposition~\ref{prop:ln} describes the mechanism for one normalisation step.

\subsection{Checking the theory against the data}
\label{sec:check}
The predictions H1--H7 are evaluated in Appendix~\ref{app:check}. The results of Section~\ref{sec:followup} support the distinction between response magnitude and orientation: the exact LeakyReLU sensitivity depends on both $|\Delta_0|$ and the activation-regime mass, whereas concentration orientation depends on the sign. Reference-dependent divergence need not follow concentration. GDN and the reference-gap predictions show where the sign rule for entropy does not carry over to the divergence readout. The controlled experiments perturb the network input; testing the heterogeneous bound and the normalisation limit layer by layer is left for future work.

\section{Discussion: Implications for Risk Monitoring and Limitations}
\label{sec:discussion}

\subsection{What the evidence supports}
\label{sec:supports}
The results separate three properties of an attention readout: whether attention changes at all under a shock, how strongly it changes, and whether the resulting ranking of events is stable across training runs. For additive attention, a single scalar computed from the weights predicts the direction of the response, exactly in theory under common shifts and in most runs in practice for shallow models. Divergence readouts add a dependence on the reference, and depth adds the effect of normalisation; both are identified and measured. Two models can therefore forecast equally well and read the same shock in opposite directions, and the weights reveal this before deployment.

\subsection{Implications for monitoring practice}
\label{sec:practice}
Users of attention-based monitors in settings where shocks are shared, such as supervisors of banking systems and operators of large server fleets, would be the ones exposed if such monitors were deployed: they could read an artefact of training as a signal. For financial institutions the issue is one of model risk and validation under distribution shift rather than of systemic-risk measurement. A market-wide fall in bank equity is a common factor move, not by itself evidence of banking distress, and the graph edges we use are return correlations, not exposures between banks. The checks we propose are cheap, and the cost falls on model builders. The checks follow from our results; we did not evaluate them as an end-to-end procedure.
\begin{enumerate}[label=(\roman*),leftmargin=2.5em]
\item \emph{Compute the sign of $\Delta_0$ before deployment.} Computing $\Delta_0$ takes one product of vectors per attention head and needs no crisis labels, and in shallow models its sign anticipated the direction of the response in most runs (Theorem~\ref{thm:entropy}). It does require a shock direction $u_0$, which we estimate from training-half market-wide events defined from returns alone; because the direction of a future shock is not known in advance, $\Delta_0$ should be computed for each direction of concern, such as falls and rallies, and a single direction fixed in advance did not separate crises in the banking case (Section~\ref{sec:bank}).
\item \emph{Report the dispersion across training runs and the worst run.} Model builders would need to report the sign of $\Delta_0$, the dispersion across training runs and the worst run alongside average accuracy, because an average hides two groups of runs that read the same shock in opposite directions.
\item \emph{Check unsigned divergence readouts against a time-averaged reference.} For flattening along a mixture path toward uniform attention, the readout falls when uniform attention is closer, in Jensen--Shannon divergence, to the reference than current attention is; for an actual common-mode shift, Proposition~\ref{prop:jsd}(d) gives the instantaneous rate, whose sign can change along the shift. Our flattening LeakyReLU runs almost always ranked event days below quiet days, but GDN shows that it depends on the reference, so the direction should be checked rather than assumed.
\item \emph{Check each block's readout separately.} In deep models the first block received the shock intact and later blocks reversed it (Section~\ref{sec:mech}); given access to each block's attention, the check needs no retraining.
\item \emph{Verify rather than repair.} The repair we tested, orienting attention signals by the sign of $\Delta_0$, reduced disagreement between runs but remained less accurate than the model's own prediction error (0.64 against 0.72). In the shallow models we tested, dot-product attention rarely reversed; in deep models both types did, so the check should be routine whatever the architecture.
\end{enumerate}
For evidence, the bank-panel results imply that validation reports should resample whole panels or machines, because runs from the same panel share data, and clustered intervals for two preregistered predictions did not exclude values below the criterion that the point estimates met.



\section{Conclusion}
\label{sec:disc}
A shock that reaches every node at once is the case in which attention-based monitors are most needed and, for additive attention, the case in which their reading depends on a quantity set by training. That quantity is a single scalar that can be computed from the weights: its sign gives the direction in which attention concentrates, the split of attention mass across activation regimes gives the size of the response, and the reference distribution determines how a divergence readout translates the two. This accounts for independently trained models that forecast equally well and read the same shock in opposite directions, and it held in most runs of the preregistered tests on server data and bank-stock panels. In deep networks normalisation reshapes what later blocks receive, while in our runs the first block still read the shock correctly. Attention-based monitors can therefore be validated beyond average accuracy at little cost, by examining shock directions, seeds and blocks.



\FloatBarrier
\bibliographystyle{plainnat}
\bibliography{references}

\clearpage
\appendix
\section{Preregistered Predictions and Outcomes}
\label{app:prereg}
\begin{table}[H]
\centering\footnotesize
\caption{All 30 preregistered predictions.}
\label{tab:allprereg}
\begin{tabular}{@{}llp{6.6cm}p{3.6cm}c@{}}
\toprule
Test & ID & Prediction & Result & Outcome\\
\midrule
Fresh server & P1 & Sign of $\Delta_0$ classifies readout direction; pooled correlation $>0.5$ & 0.993; 0.455 & Fail (C)\\
 & P2 & Information present; entropy oriented by sign $>0.70$ & 76.4\%; 0.851 & Pass\\
 & P3 & Dispersion GAT $>$ GATv2 $>$ dot-product & 0.221, 0.137, 0.011 & Pass\\
 & P4 & Shared more unstable than local, $\ge5$ of 6 machines & 6 of 6 & Pass\\
 & P5 & Same on real many-metric anomalies & 0.047 vs 0.113 & Fail (G)\\
\midrule
Bank panels & R1 & Sign rule $\ge0.75$, falls and rallies & 0.825; 0.785 & Pass\\
 & R2 & Sign change between falls and rallies flips reading ($\ge65\%$) & 64.0\% & Fail (N)\\
 & R3 & Oriented entropy $>0.65$ & 0.636; 0.635 & Fail (N)\\
 & R4 & GAT less stable than dot-product, $\ge75\%$ of panels & 21 of 21 & Pass\\
 & R5 & Falls less stable than local events & 16 of 19 & Pass\\
 & R6 & Orientation lowers seed dispersion & 0.137 vs 0.185 & Pass\\
\midrule
Larger models & S1 & Width-64 sign rule $\ge0.75$, falls and rallies & 0.785; 0.745 & Fail (N)\\
 & S2 & Per-head sign rule $\ge0.75$ & 0.835 & Pass\\
 & S3 & Head-averaged AUROC rises with positive heads & 0.328 & Pass\\
 & S4 & Two-layer: falls reversed more than local events & 11.4\% vs 1.0\% & Pass\\
 & S5 & MTAD-GAT reverses less than GAT & 14.8\% vs 47.6\% & Pass\\
 & S6 & Dot-product reverses in $\le5\%$ of runs & 0.5\% & Pass\\
\midrule
Activations & T1 & ELU: sign predicts entropy direction, falls & 0.890 & Pass\\
 & T2 & Softplus: the same & 0.905 & Pass\\
 & T3 & ELU: the same, rallies & 0.820 & Pass\\
 & J1 & Reference gap predicts inversion & $+0.07$ & Fail (G)\\
 & J2 & Larger gap, more inversion & 96.4\% vs 96.6\% & Fail (C)\\
\midrule
Realistic scale & L1 & Per-head sign rule, divergence & 0.699 & Fail (G)\\
 & L2 & Per-head sign rule, entropy & 0.689 & Fail (G)\\
 & L3 & Head-averaged AUROC rises with positive heads & 0.453 & Pass\\
 & L4 & Falls reversed more than local events & 14.3\% vs 0.0\% & Pass\\
 & L5 & Graph transformer reverses in $\le5\%$ of runs & 17.1\% & Fail (G)\\
\midrule
No layer norm & N1 & Fewer of 50 runs reverse than with normalisation (18) & 0 of 50 & Pass\\
 & N2 & Later-block score spread higher than with normalisation & 2.24 vs 0.84 & Pass\\
 & N3 & Later-block score spread does not contract ($\ge1$) & 2.24; 2.26 & Pass\\
\bottomrule
\end{tabular}
\tablenotes{All ten are failures of their registered criteria. The letter gives our post hoc reading of each: a criterion that did not test the claim (C), a narrow miss (N) or a failure of the claim itself (G). Full criteria and results are given in Tables~\ref{tab:prereg}, \ref{tab:real} and~\ref{tab:scalereal} and in Section~\ref{sec:mech}.}
\end{table}
\subsection{Checking the Theory Against the Data}
\label{app:check}
Table~\ref{tab:map} lists the predictions of Section~\ref{sec:theory}. We check them here against the results above, without any new estimation.

\textbf{Cancellation (H1).} The 29 receivers whose pre-activations did not cross the kink changed their divergence 37 times less than the 1{,}881 that did (Section~\ref{sec:discovery}), consistent with Proposition~\ref{prop:cancel}, although a classification by kink crossings is not an exact test of it. Most receivers of trained GATs cross the kink during a large common-mode shift, so the finite-shift results, Corollaries~\ref{cor:finite} and~\ref{cor:regime}, rather than the first-order theorem, are the operative mechanism for LeakyReLU.

\textbf{Sign rule (H2).} In shallow models the sign of $\Delta_0$ classified 139 of 140 fresh server runs (P1), 82.5\% and 78.5\% of runs on market-wide falls and rallies (R1), and the direction of entropy change in 89.0\% and 82.0\% of ELU runs and 90.5\% of softplus runs (T1--T3). For GDN, entropy rose for the 24 runs with $\Delta_0<0$ (AUROC 0.959) and fell for the six with $\Delta_0\ge0$ (0.176). Our shocks are 3 standard deviations. Corollary~\ref{cor:finite} covers shifts of that size when they are exactly common-mode; that the sign rule survives the departures from an exact common-mode shift in real data, in most runs, is an empirical result.

\textbf{Dot-product and multi-head attention (H3, H4).} Seed dispersion followed the ordering GAT $>$ GATv2 $>$ dot-product on fresh units (0.221, 0.137 and 0.011), an ordering the theory motivates but does not imply, and GAT was less stable than dot-product attention on 21 of 21 eligible panels. Across four heads, the head-averaged AUROC on falls rose from 0.61 with one head with $\Delta_0\ge0$ to 0.67, 0.74 and 0.81 with two, three and four, consistent with Remark~\ref{rem:gatv2}.

\textbf{The reference (H5).} Of the flattening LeakyReLU runs, 96\% inverted the readout (96.4\% against 96.6\% above and below the median gap). Almost all runs classified as flattening therefore also ranked event and quiet days backwards by the divergence readout. This is consistent with the sufficient condition of Proposition~\ref{prop:jsd}(b), but it is an empirical regularity rather than a consequence of the theory, since entropy alone does not decide the direction of the readout (Proposition~\ref{prop:jsd}(c)). J2 was tested and failed, the ceiling leaving it little power, and J1 failed on the continuous AUROC. GDN suggests that the regularity depends on the reference: in our reading its reference attention is sharp, so both flattening and sharpening move away from it, and the readout does not invert (0.849).

\textbf{Shared versus local shifts (H6).} Shared shifts were less stable than local ones on 6 of 6 fresh machines (P4), and market-wide falls less stable than local events on 16 of 19 panels (R5). Real server anomalies that move many metrics did not show the effect (0.047 against 0.113, P5); they are not common-mode shifts, which the theory does not cover. The theory does not exclude reversals under heterogeneous or local shifts, and some local-event runs did reverse.

\textbf{Depth (H7).} At realistic scale the per-head sign rule fell to 69.9\% and 68.9\% (L1, L2), and the graph transformer reversed in 17.1\% of runs (L5). The mechanism study and the sixth preregistration suggest why: later blocks receive the shock as a loss of difference between nodes rather than as a common-mode shift, and without layer normalisation none of the 50 selected runs reversed (N1). The theory therefore describes shallow models and the first block of deep ones, but not the later blocks, which no longer receive the shift that Propositions~\ref{prop:cancel} and~\ref{prop:dot} assume.

\section{Proofs}
\label{app:proofs}
\noindent\textbf{Proposition~\ref{prop:cancel}.} Let $c$ be the common slope of $\phi$ on the affine pieces that contain $y_{ij}$ and $y_{ij}+s\Delta_0$. Because $\phi$ is affine on each segment between them, $\phi(y_{ij}+s\Delta_0)=\phi(y_{ij})+c\,s\Delta_0$ for every $j\in\mathcal N(i)$, so every logit $e_{ij}$ moves by the same constant $c\,s\Delta_0$. The softmax is invariant to a constant added to all logits:
\[
\alpha^{(s)}_{ij}=\frac{\exp(e_{ij}+c\,s\Delta_0)}{\sum_{k\in\mathcal N(i)}\exp(e_{ik}+c\,s\Delta_0)}=\frac{e^{c\,s\Delta_0}\exp e_{ij}}{e^{c\,s\Delta_0}\sum_{k\in\mathcal N(i)}\exp e_{ik}}=\alpha_{ij}.
\]

\medskip\noindent\textbf{Theorem~\ref{thm:entropy}.} Write $e_{ij}(s)=\phi(y_{ij}+s\Delta_0)$. Because $\phi$ is differentiable at every $y_{ij}$, $de_{ij}/ds|_{s=0}=\Delta_0t_j$ with $t_j=\phi'(y_{ij})$, so to first order the shift is an exponential tilt of $\alpha$ by $t_j$. For a tilt $\alpha_j(\tau)\propto\alpha_je^{\tau t_j}$, $d\alpha_j/d\tau=\alpha_j(t_j-\mathbb E_{\alpha}t)$, and since $\sum_jd\alpha_j/d\tau=0$,
\[
\frac{dH}{d\tau}=-\sum_j\frac{d\alpha_j}{d\tau}\,(\log\alpha_j+1)=-\sum_j\alpha_j(t_j-\mathbb E_\alpha t)\log\alpha_j=-\Cov_{\alpha}(t,\log\alpha).
\]
Moreover $\log\alpha_j=\phi(y_{ij})-\log Z$ with $Z$ the same for every $j$, so $\Cov_\alpha(t,\log\alpha)=\Cov_\alpha(\phi'(y),\phi(y))$, which gives the formula with $\tau=s\Delta_0$. Convexity makes $\phi'$ nondecreasing, and $\phi$ is nondecreasing, so with $Y,Y'$ independent draws of $y_{ij}$ under $j\sim\alpha$, $\Cov(\phi'(Y),\phi(Y))=\tfrac12\mathbb E[(\phi'(Y)-\phi'(Y'))(\phi(Y)-\phi(Y'))]\ge0$ (Chebyshev's sum inequality), because the two factors never have opposite signs. If $\phi$ is strictly increasing the second factor is nonzero whenever $Y\neq Y'$, so the covariance vanishes only if $\phi'(Y)=\phi'(Y')$ almost surely, that is, only if $\phi'$ is constant on the support of $\alpha_{i\cdot}$. Finally, if $dH/ds|_{s=0}\neq0$, so the covariance is strictly positive and $\operatorname{sign}(dH/ds)=-\operatorname{sign}(\Delta_0)$.

\medskip\noindent\textbf{Corollary~\ref{cor:finite}.} Each $y_{ij}+s\Delta_0$ is linear in $s$, so if $\Delta_0\neq0$ it meets each of the finitely many kinks of $\phi$ at most once, and $[0,\infty)$ splits into finitely many open intervals on which every logit $\phi(y_{ij}+s\Delta_0)$ is differentiable in $s$. On each such interval the argument for Theorem~\ref{thm:entropy}, applied at $s$ rather than at 0, gives
\[
\frac{dH}{ds}=-\Delta_0\,\Cov_{\alpha(s)}\big(\phi'(y+s\Delta_0),\,\phi(y+s\Delta_0)\big),
\]
and the covariance is nonnegative by the same Chebyshev step, so $H$ is monotone in the stated direction on every interval. Because $\phi$ is continuous, the logits, the attention weights and $H$ are continuous in $s$, so $H$ is monotone on all of $[0,\infty)$. If $\Delta_0=0$ no logit moves and $H$ is constant.

\medskip\noindent\textbf{Corollary~\ref{cor:regime}.} If all $y_{ij}>0$ and $\Delta_0\ge0$, every shifted pre-activation stays positive, so Proposition~\ref{prop:cancel} applies at every $s$. If $\Delta_0<0$, the same holds while $s<\min_jy_{ij}/|\Delta_0|$. Once $s>\max_jy_{ij}/|\Delta_0|$, every $y_{ij}+s\Delta_0<0$, so $e_{ij}=\lambda(y_{ij}+s\Delta_0)$; the term $\lambda s\Delta_0$ is common to all $j$ and cancels, leaving log-ratios $\lambda(y_{ij}-y_{ik})$ against $y_{ij}-y_{ik}$ before the shift. The negative regime is symmetric: initially $e_{ij}=\lambda y_{ij}$, and once every $y_{ij}+s\Delta_0>0$ the log-ratios are $y_{ij}-y_{ik}$ against $\lambda(y_{ij}-y_{ik})$.

\medskip\noindent\textbf{Proposition~\ref{prop:dot}.} Expanding $(Q(h_i+su_0))^\top K(h_j+su_0)/\sqrt d$ gives the original logit, terms that do not depend on $j$, and $s\,x_j$, so $\alpha^{(s)}_{ij}=\alpha_{ij}e^{sx_j}/Z(s)$ with $Z(s)=\sum_k\alpha_{ik}e^{sx_k}$. Then $D(s)=\log Z(s)-s\,\mathbb E_\alpha x$, $D'(s)=\mathbb E_{\alpha^{(s)}}x-\mathbb E_\alpha x$ and $D''(s)=\Var_{\alpha^{(s)}}(x)\ge0$, with $D(0)=D'(0)=0$; hence $D$ is convex and nondecreasing on $s\ge0$, and the expansion follows from $D''(0)=\Var_\alpha(x)$. When $x$ is nonconstant on $\mathcal N(i)$, $D''>0$ throughout, because every $\alpha^{(s)}_{i\cdot}$ has the same support as $\alpha_{i\cdot}$; then $D'(s)>0$ and $D(s)>0$ for every $s>0$. The entropy derivative is the tilt formula used for Theorem~\ref{thm:entropy} with $t_j=x_j$; since $x$ and $\log\alpha$ are not functions of a common scalar, no sign follows.

\medskip\noindent\textbf{Remark~\ref{rem:gatv2}.} For GATv2,
\[
e_{ij}(s)=a^\top\phi\big(W_1(h_i+su_0)+W_2(h_j+su_0)\big)=\sum_ka_k\phi(z_{ijk}+s\,d_k),
\]
where $z_{ijk}$ is the $k$-th entry of $W_1h_i+W_2h_j$ and $d=(W_1+W_2)u_0$. Differentiating at $s=0$ gives $de_{ij}/ds=\sum_ka_kd_k\phi'(z_{ijk})=t_j$. Each summand carries its own sign through $a_kd_k$, so $t_j$ is not a single signed multiple of a nondecreasing function of one score, and the argument of Theorem~\ref{thm:entropy} does not apply. With several heads, each head $h$ has its own pair $(a_1^{(h)},a_2^{(h)})$ and hence its own $\Delta_0^{(h)}=(a_1^{(h)}+a_2^{(h)})^\top u_0$.

\medskip\noindent\textbf{Proposition~\ref{prop:ref}.} Write $H(p)=-\sum_jp_j\log p_j$ for $p$ on the probability simplex. Softmax weights are strictly positive, so every $\alpha_{i\cdot,t}$ lies in the interior of the simplex, where $\partial^2(-p_j\log p_j)/\partial p_j^2=-1/p_j<0$; $H$ is a sum of strictly concave functions of separate coordinates and is therefore strictly concave. Jensen's inequality for the concave $H$ and the uniform average over $t$ gives
\[
H(\bar\alpha_{i\cdot})=H\Big(\frac1T\sum_t\alpha_{i\cdot,t}\Big)\ge\frac1T\sum_tH(\alpha_{i\cdot,t}).
\]
By strict concavity, equality holds only if all $\alpha_{i\cdot,t}$ coincide, that is, only if $\alpha_{i\cdot,t}$ is constant over the period.

\medskip\noindent\textbf{Proposition~\ref{prop:jsd}.} The reference $q$ is an average of softmax weights, so its entries are positive. With $m=(p+q)/2$,
\[
J(p)=\tfrac12\mathrm{KL}(p\|m)+\tfrac12\mathrm{KL}(q\|m)=\sum_jq_jf(p_j/q_j),\qquad f(t)=\tfrac12\Big[t\log\frac{2t}{1+t}+\log\frac{2}{1+t}\Big].
\]
Since $f'(t)=\tfrac12\log\big(2t/(1+t)\big)$ and $f''(t)=1/\big(2t(1+t)\big)>0$ for $t>0$, $f$ is convex, and $J$, a positively weighted sum of convex functions of the linear maps $p\mapsto p_j/q_j$, is convex. (a) follows from convexity and $J(q)=0$. (b) follows from convexity; if $\lambda>0$ and $J(u)<J(\alpha)$ then $(1-\lambda)J(\alpha)+\lambda J(u)<J(\alpha)$. (c) Take $q=(0.60,0.40)$, $\alpha=(0.55,0.45)$ and $\alpha'=(0.51,0.49)$: $H(\alpha')>H(\alpha)$, and with natural logarithms $J(\alpha)=0.00128$ and $J(\alpha')=0.00411$. (d) Differentiating $J(p)=\tfrac12\sum_j\big[p_j\log\frac{2p_j}{p_j+q_j}+q_j\log\frac{2q_j}{p_j+q_j}\big]$ gives $\partial J/\partial p_j=\tfrac12\log\frac{2p_j}{p_j+q_j}$, because the remaining terms, $\tfrac12\big(1-\frac{p_j}{p_j+q_j}-\frac{q_j}{p_j+q_j}\big)$, vanish. Along the shift, as in the proof of Theorem~\ref{thm:entropy}, $d\alpha_j/ds=\Delta_0\,\alpha_j(t_j-\mathbb E_{\alpha}t)$ with $t_j=\phi'(y_{ij}+s\Delta_0)$, so
\[
\frac{dJ}{ds}=\frac{\Delta_0}{2}\sum_j\alpha_j(t_j-\mathbb E_\alpha t)\log\frac{2\alpha_j}{\alpha_j+q_j}=\frac{\Delta_0}{2}\,\Cov_{\alpha(s)}\Big(\phi'(y+s\Delta_0),\log\frac{2\alpha(s)}{\alpha(s)+q}\Big).
\]

\section{Numerical Checks of the Theoretical Results}
\label{sec:numerics}
\textbf{Entropy sign.} For Theorem~\ref{thm:entropy}, receivers had 3 to 11 neighbours with pre-activations drawn from $\mathcal N(0,1.5^2)$ and $\Delta_0\sim\mathcal N(0,1)$, and $dH/ds$ was computed by finite differences with $s=10^{-4}$; the closed form matched finite differences to six decimal places. The sign rule held in every case for LeakyReLU, ELU and softplus (3{,}782, 3{,}879 and 4{,}000 receivers with a nonzero response) and failed in 70 of 4{,}000 for GELU, which is not convex.

\textbf{Regimes and dot-product attention.} For LeakyReLU, crossing the kink gives the finite-size version: for Corollary~\ref{cor:regime}, 153 of 153 and 166 of 166 eligible random receivers satisfied the blind and threshold cases. The exponential-tilt identity of Proposition~\ref{prop:dot} held to $10^{-15}$.

\textbf{Shifts of any size.} For Corollary~\ref{cor:finite}, receivers had 2 to 11 neighbours with the same distributions, and entropy was evaluated at 121 equally spaced shift sizes from 0 to 6; no step went in the wrong direction by more than $10^{-12}$ in any of 20{,}000 random receivers per activation for LeakyReLU, ELU and softplus.

\textbf{Divergence readout.} For Proposition~\ref{prop:jsd}(d), with references drawn uniformly from the simplex, the closed form matched central finite differences (step $10^{-6}$) with an absolute error below $10^{-9}$ in all 2{,}000 random cases (largest $1.5\times10^{-10}$).

\end{document}